%% file: cag_nest.tex
\documentclass[10pt,twocolumn]{article}
\input{preamble}

\usepackage{algorithm,algpseudocode}
\providecommand{\cmark}{\ensuremath{\checkmark}}

\graphicspath{{figs/}}

\begin{document}
\twocolumn[{%
\vspace*{-0.25in}
\begin{center}
{\fontsize{14}{17}\selectfont\bfseries \strut When Should Models Adapt?\\ \strut Risk-Controlled Test-Time Adaptation for\\ \strut Out-of-Distribution (OOD) Generalization via Conformal Prediction}\\[0.9em]
{\normalsize Linhe Zheng$^{1,*}$\quad Zhuolin Zhong$^{2}$\quad Ziyan Chen$^{3}$\quad Yanjun Li$^{2}$}\\[0.3em]
{\small $^{1}$University of New South Wales\quad $^{2}$Huazhong University of Science and Technology\quad $^{3}$The University of Sydney}\\[0.2em]
{\small\texttt{z5619405@ad.unsw.edu.au}\quad\texttt{u202490056@hust.edu.cn}\quad\texttt{ziyan.chen@sydney.edu.au}}\\[0.2em]
{\footnotesize $^{*}$First author.\quad Code: \url{https://github.com/linhe417/cag-nest}}
\end{center}
\vspace{0.9em}
}]

\begin{abstract}
\noindent Test-time adaptation (TTA) helps on average but often hurts: applied always, published TTA methods lower accuracy on up to 92\% of corruption domains, and without target labels nobody can tell when. We study the deployment decision itself: should a label-free update be used on this batch, and on which points? An update changes predictions only on its \emph{flip set}, where it disagrees with the deployed model; the flip set is observed, only how its flips split into corrections and errors is not. \ours{} learns this split from labelled shift domains, applies an update only to flips expected to be corrections, and calibrates the decision by conformal prediction over domains, so that, under exchangeability of calibration and deployment domains, it is worse than the deployed model on at most an $\alpha$ fraction of new domains, whatever the learned split. On CIFAR-10-C, CIFAR-100-C and ImageNet-C with ten TTA methods or nine learning rates, \ours{} keeps the harm rate at 0--7\% and, on unseen corruption types, beats the best of nine label-free baselines by 1.5--4.9 points, and any single update chosen with the test labels or by an A/B test with 300 labels per domain. A simpler point-wise gain regressor performs within 0.2 points of \ours{}, suggesting that learning which flips to retain accounts for most of the improvement. With a ResNet-50 \ours{} stays below $\alpha$ on held-out natural shifts, and so it does on census data, with a ViT and on single-image and continual streams, but it fails when the labelled shifts are unlike the deployment shift, as for zero-shot CLIP on held-out groups; 98 of 108 pre-registered checks pass.
\end{abstract}

\section{Introduction}
A deployed model sees data that drift away from its training distribution, and a common response is to update it on the fly. TTA methods re-estimate normalisation statistics \citep{schneider2020improving}, minimise prediction entropy \citep{wang2021tent,niu2022efficient,niu2023towards,lee2024entropy}, adjust the classifier \citep{iwasawa2021test,boudiaf2022parameter} or train on their own pseudo-labels \citep{lee2013pseudo,wang2022continual}. They help on average, but the average hides many domains where they hurt \citep{zhao2023pitfalls,press2023rdumb}. On CIFAR-10-C and CIFAR-100-C (\cref{S-fig:teaser}) each of ten published methods, applied always, harms at least 37\% of 300 test domains, and on ImageNet-C two of them harm more than 80\%.

The decision whether to adapt must be made without target labels. Label-free accuracy estimation is impossible without assumptions \citep{bendavid2010theory}, selecting among adaptation methods from unlabelled evidence is not identifiable in general \citep{jhawar2026identifiable}, and accuracy proxies \citep{garg2022leveraging,lee2024aetta,deng2023confidence,xie2024mano} are misled exactly when adaptation collapses, since a collapsed model is confident.

\begin{figure*}[t]
\centering
\includegraphics[width=\textwidth]{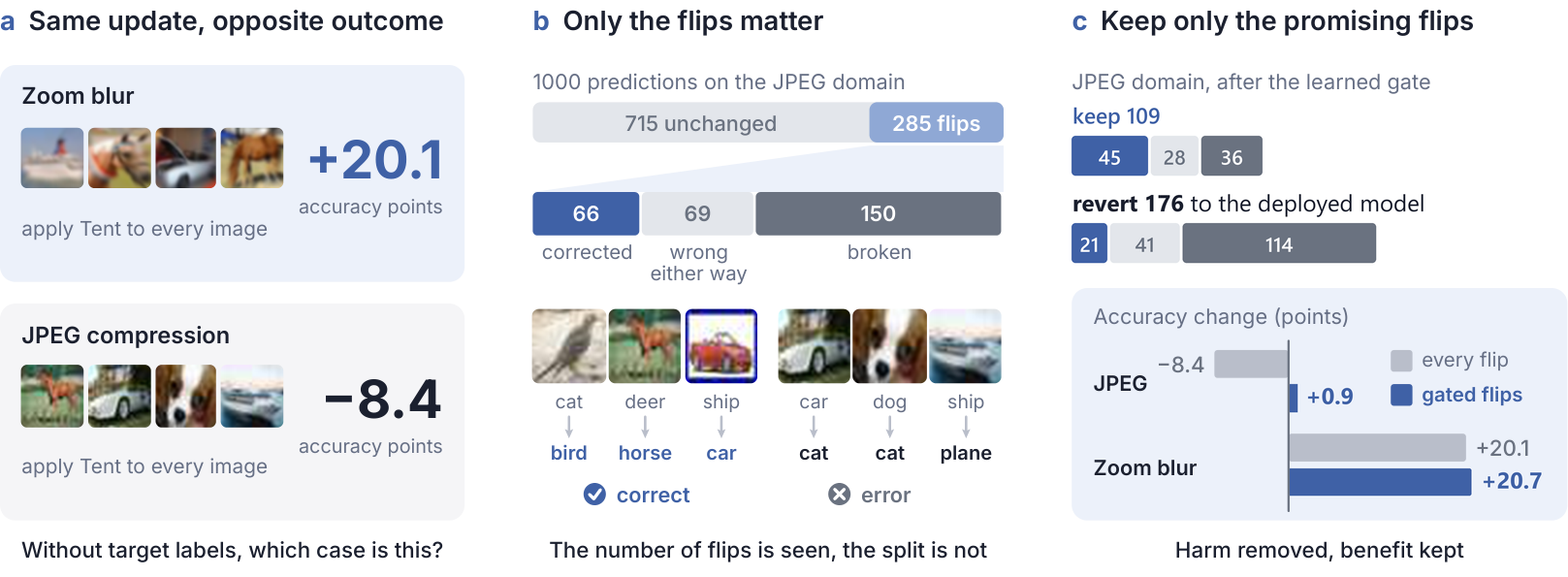}
\vspace{-1.8em}
\caption{\textbf{The same update helps on one domain and hurts on another; only its flips decide.} Tent on two CIFAR-10-C domains (ResNet-20, 1000 images, batch 16). (b) On JPEG it changes 285 predictions: 66 corrections, 150 errors, 69 wrong either way. (c) The gate of \ours{} ($t=-0.1$, JPEG held out) keeps 109 of these flips; applying Tent only to them turns $-8.4$ into $+0.9$ points, and $+20.1$ into $+20.7$ under zoom blur.}
\label{fig:motivation}
\end{figure*}

We reason about the \emph{gain} of the update over the deployed model rather than its accuracy. Where the two models agree the update changes nothing; all uncertainty sits on the flip set, whose size is observed (\cref{fig:motivation}). We learn how flips split into corrections and errors from labelled shift domains, use it to decide \emph{which flips to keep}, and calibrate the decision over domains so that its harm probability is at most $\alpha$ however good the learned law is. A deployment rule should (R1) need no target labels, (R2) bound the probability of being worse than the deployed model on a new domain, and (R3) be free to use an update only where it helps. R3 matters: on held-out corruption types an oracle that applies one update only to its corrections gains 14.4--20.1 points, the best whole update 7.0--15.7 (\cref{tab:main}). Flip counts, learned gates and conformal calibration each exist, but no published rule meets all three (\cref{tab:req}). Our main finding is that gating matters more than choosing: a label-free gate, calibrated over domains, beats every whole update on every corruption benchmark, even one chosen with the test labels, and on two of three natural shifts with a ResNet-50. Our contributions are:
\begin{itemize}
\item the reduction of the gain to the flip set and a domain-level conformal calibration that bounds the probability of a harmful deployment by $\alpha$ for any score (\cref{sec:setup,sec:conformal});
\item \ours{}, a point-wise rule that gates out flips expected to hurt, nests the choice so that the calibration score is tight, and tunes itself on reference domains only, with sharp bounds under a sensitivity parameter $\G$ \citep{rosenbaum2002observational} as an interpretable score (\cref{sec:gamma,sec:nest});
\item a pre-registered evaluation on three corruption benchmarks, three natural image shifts and census data, with CNNs, a ViT and zero-shot CLIP, single-image and continual updates, against nine label-free baselines, an oracle and an A/B test, with stress tests and failures that show where the guarantee ends (\cref{sec:exp}).
\end{itemize}

\begin{table}[t]
\centering\footnotesize
\caption{\textbf{Requirements met} by deployment rules as published, each under its own assumptions. R1 no target labels at deployment, R2 bound on the chance of harm on a new domain, R3 point-wise use of an update.}
\label{tab:req}
\setlength{\tabcolsep}{3pt}
\begin{tabular}{lccc}
\toprule
Rule & R1 & R2 & R3\\
\midrule
Accuracy proxies \citep{garg2022leveraging,xie2024mano} & \cmark & -- & --\\
Learned selector \citep{jhawar2026identifiable} & \cmark & -- & --\\
PAC-Bayes certificate \citep{ariq2026certifying} & \cmark & \cmark & --\\
Labelled audit, A/B test \citep{balachandran2026pay} & -- & \cmark & --\\
Gated fusion \citep{lai2023improving} & \cmark & -- & \cmark\\
\ours{} (ours) & \cmark & \cmark & \cmark\\
\bottomrule
\end{tabular}
\vspace{-0.8em}
\end{table}

\section{Setup}\label{sec:setup}
A model $f_0$ is deployed and a finite menu $\A$ of updates is available; update $a$ produces $f_a$, which may depend on the unlabelled target batch $X_{1:m}$. We see black-box predictions of $f_0$ and $f_a$. Let $h_i^a=\mathbf 1\{Y_i=f_a(X_i)\}-\mathbf 1\{Y_i=f_0(X_i)\}\in\{-1,0,1\}$ and $G_T(a)=\frac1m\sum_ih_i^a$, the realised gain under 0-1 loss; a deployment is \emph{harmful} if $G_T\le0$. We also have $N$ labelled \emph{shift domains} on which every update was run, split into reference domains $\R$, used to learn how flips behave, and calibration domains $\C$, used to set the level. In our image experiments they are corrupted and resampled copies of labelled data, so they need no target data.

\begin{proposition}[Flip-set localisation]\label{prop:local}
Let $D_a=\{i:f_0(X_i)\ne f_a(X_i)\}$. Then $h^a_i=0$ off $D_a$ and $G_T(a)=\frac{|D_a|}{m}\bar h_{D_a}$, with $\bar h_{D_a}$ the mean of $h^a$ on $D_a$. Without assumptions the sharp identification set of $G_T(a)$ is $[-|D_a|/m,|D_a|/m]$, whereas that of the accuracy of $f_a$ is $[0,1]$.
\end{proposition}
The first factor is observed, so the problem reduces to the outcome law on the flip set. For example, an update that changes 100 of 1000 predictions, 60 for the better and 40 for the worse, gains 2 points, and 6 if applied only to the 60 corrections; without labels only the 100 is known.

\section{An interpretable score: sharp bounds on the flip set}\label{sec:gamma}
This section gives an interpretable score; the guarantee of \ours{} does not depend on it (\cref{sec:conformal}). Let $r(x)=(p_-,p_0,p_+)$ be a reference law of $h$ for a flip point with label-free features $x$, a table over strata or a classifier (\cref{sec:nest}).

\begin{assumption}[$\G$-odds shift]\label{ass:gamma}
For each $i\in D_a$ the law $q_i$ of $h_i$ given $X_{1:m}$ satisfies $\frac{q_i(z)/r(z)}{q_i(z')/r(z')}\le\G^2$ for all $z,z'\in\{-1,0,1\}$.
\end{assumption}
At $\G=1$ the target behaves like the reference on the flip set; as $\G\to\infty$ the assumption is vacuous. Equivalently $q_i\propto r\rho$ with $\rho\in[\G^{-1},\G]^3$, the marginal-sensitivity model of causal inference \citep{tan2006distributional,zhao2019sensitivity,dorn2023sharp} applied to the three outcomes of a model comparison.

\begin{theorem}[Sharp bounds]\label{thm:sharp}
Under \cref{ass:gamma} the sharp set of $\E_q[h]$ is $[\Delta^-_\G(r),\Delta^+_\G(r)]$ with
\[
\Delta^-_\G=\frac{p_+/\G-\G p_-}{p_+/\G+\G p_-+c^-p_0},\ \ c^-=\begin{cases}\G^{-1}&p_+/\G<\G p_-,\\ \G&\text{otherwise,}\end{cases}
\]
and $\Delta^+_\G=\Delta^-_{1/\G}$, i.e.\ $\G$ replaced by $\G^{-1}$ (equivalently, $-\Delta^-_\G$ with $p_+$ and $p_-$ exchanged).
\end{theorem}

\begin{corollary}[Odds criterion]\label{cor:odds}
$\Delta^-_\G>0$ iff $p_+/p_->\G^2$, whatever $p_0$. The robustness value of a flip is $\G^\star=\sqrt{p_+/p_-}$, the square root of the positive-to-negative flip ratio of backward-compatible updates \citep{bansal2019updates,yan2021positive}.
\end{corollary}

Summed over a flip set, the bounds give a lower confidence bound on the gain. If, in addition, labels are independent within a batch given the inputs, the sign of the flip-averaged bound separates updates that no valid label-free rule deploys reliably from those a certificate deploys once flips and reference data are plentiful (\cref{S-thm:valid,S-thm:optimal}; proofs in \cref{S-app:proofs}).

\section{Calibration over domains}\label{sec:conformal}
\Cref{ass:gamma} cannot be checked without labels. We replace it by an assumption that can be argued from how domains are collected: the calibration domains $E_1,\dots,E_n$ and the deployment domain $E_{n+1}$ are exchangeable given the reference. For any family of rules indexed by $\G$ on a finite grid $\mathcal G\subset(0,\infty)$, let the score $S_j$ of a domain be the largest $\G\in\mathcal G$ at which the rule deploys a harmful predictor on $E_j$ (0 if none), let $\hat\G$ be the $\lceil(n+1)(1-\alpha)\rceil$-th smallest score ($+\infty$ if $n$ is too small), and use the rule at $\G'=\min\{\G\in\mathcal G:\G>\hat\G\}$, keeping $f_0$ if no such point exists.

\begin{theorem}[Distribution-free validity]\label{thm:conformal}
The calibrated rule deploys a harmful predictor on $E_{n+1}$ with probability at most $\alpha$, with no assumption on $\G$, on the labels, on how the reference relates to the target, or on monotonicity of the rule in $\G$.
\end{theorem}
The sensitivity model and the reference law now act as a structured conformity score that affects only power. We let $\G$ range below one too, so calibration can spend the $\alpha$ budget when the reference is pessimistic. Replacing the quantile by a fixed-sequence binomial test of ``harm rate $>\alpha$'' (Learn then Test, LTT; \citealp{angelopoulos2021learn}) gives instead $\Pr\{\text{harm rate}\le\alpha\}\ge1-\delta$ over the calibration draw; with $\alpha=\delta=0.1$ it needs at least 22 calibration domains to deploy.

\begin{figure*}[t]
\centering
\includegraphics[width=\textwidth]{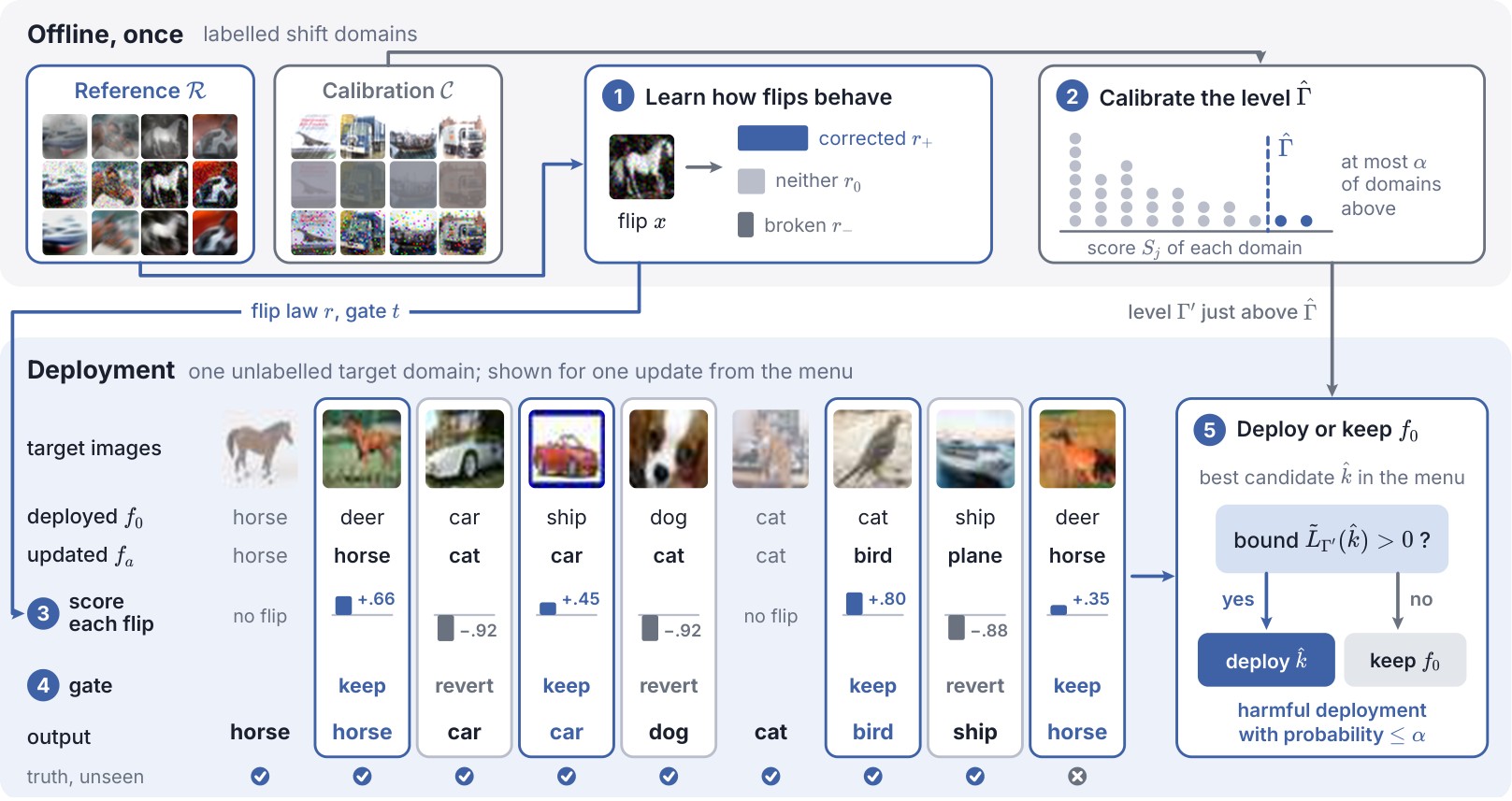}\vspace{-0.1em}
\caption{\textbf{\ours{} at a glance.} $\R$ fits the flip law $r$ and gate $t$; $\C$ sets $\hat\G$. On a target batch, flips expected to hurt are reverted to $f_0$, and the best gated candidate is deployed iff its bound at $\G'$ is positive. Example flips are illustrative.}
\label{fig:pipeline}
\end{figure*}

\begin{table*}[t]
\centering
\caption{\textbf{Held-out corruption types} (30 splits per column, $\alpha=0.1$): harm rate (\%) / mean accuracy gain (points). Bold: largest gain with harm $\le\alpha$. Superscripts name the best baseline (LS learned selector, RM risk monitor). Last row: one update applied only to its corrections, chosen with the test labels. --: no harm by construction (oracles). CIFAR-10-C is development data; other variants in \cref{S-tab:heldoutall}. Held-out types are not exchangeable with the calibration domains, so these harm rates are empirical, not guaranteed.}
\label{tab:main}
\small
\setlength{\tabcolsep}{4.2pt}
\begin{tabular}{lcccccc}
\toprule
& \multicolumn{2}{c}{CIFAR-10-C (ResNet-20)} & \multicolumn{2}{c}{CIFAR-100-C (ResNet-26)} & \multicolumn{2}{c}{ImageNet-C (ResNet-50)}\\
\cmidrule(lr){2-3}\cmidrule(lr){4-5}\cmidrule(lr){6-7}
Rule & 10 methods & 9 learning rates & 10 methods & 9 learning rates & 10 methods & 9 learning rates\\
\midrule
\input{tables/std_heldout_main.tex} 
\bottomrule
\end{tabular}
\vspace{-0.4em}
\end{table*}

\section{\ours: calibrated point-wise updates}\label{sec:nest}
\paragraph{A learned reference law.} We learn $r(x)$ with a gradient-boosted multinomial classifier on the flip points of the reference domains. Its label-free features combine point signals (agreement of other candidates with $f_a(x)$, confidences of $f_0$ and $f_a$, frequency of the new label in the batch), domain context (batch size, flip rate, change of entropy and confidence) and out-of-fold outcome rates of the label transition $(f_0(x),f_a(x))$ in the reference domains, shrunk towards the rates of the update with strength $M=10$. The classifier is shrunk towards a stratified law with weight $n_\R/(n_\R+16)$ (CAG-blend). Each domain gives hundreds of flip points, so the law is learned from few domains; it only shapes the score, so validity never depends on it.

\paragraph{Gated candidates.} Each flip $i\in D_a$ has a score $d_a(i)=r_+(x_i)-r_-(x_i)$. An update that repairs most of its flips but breaks some is deployed by a whole-update rule with its harmful flips or not at all. The gated update $f_{a|t}$ uses $f_a$ on flips with $d_a(i)>t$ and $f_0$ elsewhere. It is again a label-free function of the batch, so \cref{prop:local,thm:conformal} apply, and its gain can exceed $\max_aG_T(a)$.

\paragraph{Discount and nesting.} Gated candidates always look at least as good as their whole update, so letting them compete freely inflates $\hat\G$. With $L_\G$ the summed point bound, we credit only part of the excess, $\tilde L_\G(f_{a|t})=L_\G(f_a)+\kappa(L_\G(f_{a|t})-L_\G(f_a))$, and \emph{nest} the decision: the candidate $\hat k$ with the largest discounted bound at $\G=1$ is fixed first, and deployed at $\G$ iff $\tilde L_\G(\hat k)>0$ (\cref{alg:nest}, \cref{fig:pipeline}).

\begin{algorithm}[t]
\caption{\ours{} on one test batch}\label{alg:nest}
\small
\begin{algorithmic}[1]
\Require batch $X_{1:m}$, $f_0$, menu $\A$; point law $r$ and $(t,\kappa)$ fitted on $\R$; $\G'$ from $\C$ (\cref{thm:conformal}; none if $\hat\G\ge\max\mathcal G$)
\For{$a\in\A$}
  \State $D_a\gets\{i:f_a(X_i)\ne f_0(X_i)\}$;\ \ $d_a(i)\gets r_+(x_i)-r_-(x_i)$
  \State $L_\G(f_a)\gets\sum_{i\in D_a}\Delta^-_\G(r(x_i))$
  \State $L_\G(f_{a|t})\gets\sum_{i\in D_a:\,d_a(i)>t}\Delta^-_\G(r(x_i))$
\EndFor
\State $\mathcal K\gets\{f_a\}\cup\{f_{a|t}\}$ with discounted bounds $\tilde L_\G$
\State $\hat k\gets\arg\max_{k\in\mathcal K}\tilde L_1(k)$ \Comment{choose once}
\If{$\G'$ exists and $\tilde L_{\G'}(\hat k)>0$} \Return $\hat k$ \Else\ \Return $f_0$ \EndIf
\end{algorithmic}
\end{algorithm}

\begin{proposition}[Nesting makes the score tight]\label{prop:nested}
Let a rule deploy a predictor $\hat k$ that does not depend on $\G$ at the grid points $\G\le e$ and at no others. Then $S=e$ if $\hat k$ is harmful and $S=0$ otherwise, and the calibrated rule is harmful on $E_{n+1}$ iff $S_{n+1}>\hat\G$. Its harm probability thus equals the miscoverage of the conformal quantile: at most $\alpha$, and at least $\alpha-1/(n+1)$ if the scores have no ties (ties, from the finite grid or at $S=0$, only lower it).
\end{proposition}
\ours{} meets the condition, since $\Delta^-_\G$ and hence $\tilde L_\G(\hat k)$ are non-increasing in $\G$. A rule that switches predictors as $\G$ changes can deploy a harmless predictor at $\G'$ while $S_{n+1}\ge\G'$, so it is only conservative.

\paragraph{Self-tuning.} $t$ and $\kappa$ are chosen among 16 rules (CAG-blend and the nested rule on $t\in\{-0.2,-0.1,0\}\times\kappa\in\{0,.25,.5,.75,1\}$) by calibrating on one half of the out-of-fold reference domains and measuring gain on the other, both ways. The choice depends on $\R$ only, so \cref{thm:conformal} applies unchanged.

\paragraph{Which score?} The bounds $\Delta^-_\G$ are one admissible score. Deploying the candidate with the largest expected gain under $r$ when it exceeds a calibrated threshold keeps the guarantee and performs about as well (\cref{S-tab:score}; uncalibrated it harms 10.7\% of stream domains): the learned law and the gate produce the gain, the calibration the safety. A regression of the flip gain on the same features does as well (within 0.2 points); a confidence-difference gate gains 1.5--12.8 less (\cref{S-tab:pointwise}).

\paragraph{Safe mode (optional).} Safe mode keeps $f_0$ when the Gaussian-kernel mass of calibration domains around the test domain, in standardised label-free domain features, is below 3. It only removes deployments, so the guarantee is kept, at a cost in power (\cref{sec:shift}).

\begin{table*}[t]
\centering\small
\caption{\textbf{Mixed-corruption streams}, $N=160$ (20 splits): harm (\%) / gain (points). Each domain mixes three corruptions at severity 3 or 5 with batch size 4 or 16 and a uniform, skewed or class-sorted label order. LS learned selector, NN nuclear norm. Gate oracle over all 300 domains; --: no harm by construction. Other variants in \cref{S-tab:wildall}.}
\label{tab:wild}
\setlength{\tabcolsep}{4pt}
\begin{tabular}{lcccccc}
\toprule
& \multicolumn{2}{c}{CIFAR-10-C streams} & \multicolumn{2}{c}{CIFAR-100-C streams} & \multicolumn{2}{c}{ImageNet-C streams}\\
\cmidrule(lr){2-3}\cmidrule(lr){4-5}\cmidrule(lr){6-7}
Rule & 10 methods & 9 learning rates & 10 methods & 9 learning rates & 10 methods & 9 learning rates\\
\midrule
\input{tables/wild_n160_main.tex} 
\bottomrule
\end{tabular}
\end{table*}

\begin{figure*}[t]
\centering
\includegraphics[width=\textwidth]{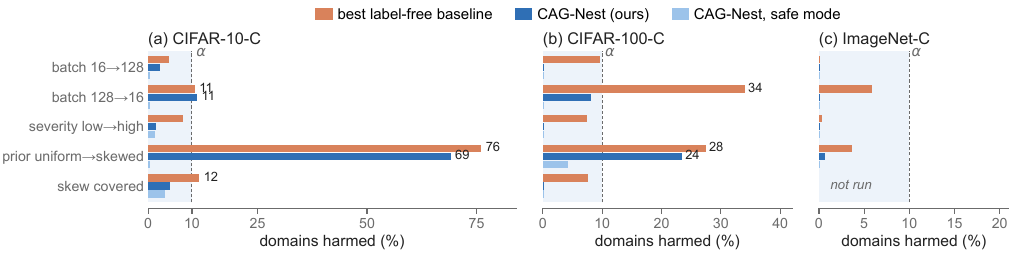}
\vspace{-1.7em}
\caption{\textbf{Stress tests} on the 10-method menu (5 splits each): calibrate on one condition, test on another; numbers are harm rates above $\alpha$ (dashed line, shaded: below $\alpha$); own scale per panel. ``Skew covered'': skewed domains of half of the corruption types are added to calibration, those of the other half are tested (mean of both directions; not run on ImageNet-C). The baseline is the best one on held-out corruption types.}
\label{fig:shift}
\end{figure*}

\section{Experiments}\label{sec:exp}
\paragraph{Benchmarks.} CIFAR-10-C, CIFAR-100-C and ImageNet-C \citep{hendrycks2019benchmarking} with a public ResNet-20, a ResNet-26 we trained on CIFAR-100 and the torchvision ResNet-50 \citep{he2016deep}. Each benchmark has 300 domains: 15 corruptions $\times$ 5 severities $\times$ \{uniform, Dirichlet(0.4)-skewed\} class prior $\times$ batch size \{16, 128\}, with 1000 images (5000 on ImageNet-C). Harder \emph{streams} are described in \cref{tab:wild}, other shifts and models in \cref{sec:beyond}.
\paragraph{Menus.} The \emph{method menu} has ten updates: BN adaptation \citep{schneider2020improving}, Tent \citep{wang2021tent} at its default and a 10--20 times larger learning rate (Tent-hi), pseudo-labelling \citep{lee2013pseudo}, EATA \citep{niu2022efficient}, SAR \citep{niu2023towards}, DeYO \citep{lee2024entropy}, LAME \citep{boudiaf2022parameter}, T3A \citep{iwasawa2021test} and CoTTA \citep{wang2022continual}. The \emph{learning-rate menu} has Tent, EATA and SAR at $0.1\times$, $1\times$ and $10\times$ their default rate.
\paragraph{Protocol.} With $N\in\{20,64,160,240\}$ labelled domains (20 random splits each), half are reference and half calibration domains, and all others are test domains. To test transfer to unseen corruption types we also hold out each type in turn (its 20 domains are tested; the other 280 are labelled; 2 splits per type). \Cref{thm:conformal} covers random splits; held-out types and the stress tests (\cref{sec:shift}) break exchangeability, so their harm rates are empirical. We report the harm rate over test domains and the mean accuracy gain in points (0 when $f_0$ is kept) at $\alpha=0.1$.
\paragraph{Baselines.} Each baseline score gets the same calibration on the same splits: confidence and ATC differences \citep{garg2022leveraging}, a learned selector on domain statistics \citep{jhawar2026identifiable}, a risk monitor \citep{schirmer2025monitoring}, a disagreement-discrepancy critic \citep{rosenfeld2023almost}, AETTA \citep{lee2024aetta}, COT \citep{lu2023characterizing}, MaNo \citep{xie2024mano} and the nuclear norm \citep{deng2023confidence}, each with conformal and LTT calibration, plus DISCERN \citep{balachandran2026pay} and ``always deploy the update best on calibration''. We report the best baseline per setting among those with harm $\le12\%$, which favours the baselines. The oracle deploys, per domain, the single update chosen with the test labels.
\paragraph{Registration.} The point features and the nested rule were developed on CIFAR-10-C and a digits benchmark, so CIFAR-10-C is development data. Before any CIFAR-100-C or ImageNet-C result was computed we registered \ours{} (self-tuned), its safe mode and 12 criteria and ran the frozen code on a separate cluster. On the two clean benchmarks 57 of 61 checks pass; the failures are the cost of safe mode and two predictions about ImageNet-C. The later experiments of \cref{sec:beyond} were registered the same way; 41 of 47 of their checks pass and 3 could not be evaluated (\cref{S-app:prereg}).

\subsection{Main results}
\emph{In short,} in every column of \cref{tab:main,tab:wild} \ours{} keeps the harm rate below $\alpha$ and gains more than the best single update chosen with the test labels.

\emph{Gating matters more than choosing.} On held-out corruption types (\cref{tab:main}, \cref{S-fig:main}) \ours{} gains 12.8 and 11.9 points on CIFAR-100-C and 16.9 and 16.9 on ImageNet-C, against 7.9, 8.0, 15.3 and 15.0 for the best baseline and 9.8, 8.8, 15.7 and 15.7 for the best single update chosen with labels. No rule that deploys whole updates can reach the oracle; \ours{} exceeds it in every column because it removes harmful flips inside an update, a choice the oracle does not have. It is therefore not a fair ceiling for a point-wise rule: an oracle that gates one update with the test labels gains 14.4--20.1 points (last row), and \ours{} reaches 66--84\% of it.

\emph{The guarantee holds with room to spare.} The harm rate of \ours{} is 0.0--0.3\% on the clean benchmarks and 3.5--6.7\% on CIFAR-10-C, below $\alpha$ everywhere, also under LTT calibration. It is not bought by abstaining: \ours{} deploys in at least 99.9\% of held-out domains. The bound holds on average over calibration draws: in the random-split settings of \cref{S-tab:ablation} the harm rate of a single split exceeds $\alpha$ in 0--20\% of the splits.

\emph{Learning rates are a risky choice too:} always deploying the rate best on calibration harms 37--60\% of CIFAR domains (\cref{tab:main}).

\emph{Streams.} On mixed-corruption streams with tiny batches always deploying the update best on calibration harms 54--83\% of domains. \ours{} gains 2.4--6.8 points at harm 0.4--8.8\%, 1.8--5.6 times the gain of the best baseline and above the oracle in all six settings (\cref{S-fig:main}, right; \cref{tab:wild}).

\emph{Ensembles and labelled tests} (\cref{S-app:extra}). A majority vote of $f_0$ and the menu harms 27--58\% of the CIFAR domains and 59--76\% of the stream domains (on ImageNet-C 2--3\%, at 12.0--12.6 points). An A/B test with 300 labels per test domain and a one-sided sign test at $\alpha/|\A|$ harms at most 0.1\% of domains but gains only 6.4--8.6 points on CIFAR and 14.9 on ImageNet-C.

\emph{What it costs.} \ours{} spends labels once, offline, on $N$ shift domains that can be synthesised from labelled source data (64{,}000--160{,}000 labels on CIFAR); the A/B test spends 300 labels per test domain at every deployment. The decision takes 0.12\,s per CIFAR-10-C domain on one CPU thread; the cost is running the menu. BN, LAME and T3A cost about four forward passes of $f_0$ per point and keep 91\% of the gain on held-out CIFAR-10-C types (\cref{S-tab:menu}); the ten-method menu costs about 60.

\emph{Number of labelled domains.} With $N=64$ (32 reference, 32 calibration domains) \ours{} already exceeds the oracle on CIFAR-100-C and ImageNet-C, and its harm rate falls as $N$ grows (\cref{S-fig:ndom}).

\subsection{Where the guarantee fails}\label{sec:shift}
\Cref{thm:conformal} needs the test domain to be exchangeable with the calibration domains. We break this on purpose by calibrating on one condition and testing on another (5 splits each; \cref{fig:shift}, \cref{S-tab:shift}). On images, shifts that do not change how flips behave are harmless: batch 16$\to$128 and low$\to$high severity leave the harm rate of \ours{} at 0.0--2.7\%. Shifts that do change it break every rule: uniform$\to$skewed class priors raise it to 69\% on CIFAR-10-C and 24\% on CIFAR-100-C (best baselines 76\% and 28\%), and on learning-rate menus batch 128$\to$16 gives 74\% on both CIFAR benchmarks, because high learning rates collapse on small batches. ImageNet-C is unaffected (0.0--1.5\%). On census data batch 16$\to$128 and a low-to-high-income prior shift give 16.7\% and 34\% (\cref{S-app:acs}).

\emph{Two remedies.} Safe mode recognises most such test domains and removes the failures (harm 0.0--5.6\%), but it also abstains on some in-distribution domains and costs 1.5--2.0 points at $N=160$, more than the one point we had registered, so it is off by default. Better, the shift can be covered in calibration: adding the skewed domains of half of the corruption types to the labelled domains and testing the skewed domains of the other half (\cref{fig:shift}, ``skew covered''; \cref{S-app:skew}) brings the harm rate of \ours{} from 69\% to 0.3\% and 9.8\% on CIFAR-10-C and from 24\% to 0.0\% in both directions on CIFAR-100-C, at gains of 7.4--13.0 points, 1.1--4.1 points above the oracle. Skewed domains can be produced by resampling labelled data, so a class-prior change is a shift one can calibrate for.

\subsection{Natural shifts, other models and streams}\label{sec:beyond}\label{sec:acs}
\begin{table}[t]
\centering
\caption{\textbf{Beyond synthetic corruptions}: held-out groups, $\alpha=0.1$, harm (\%) / gain (points). Always: harm of always deploying the update best on calibration; baseline: best label-free baseline with harm $\le12\%$; oracle: best single update chosen with test labels. Orange: harm above $\alpha$. Seen splits in \cref{S-tab:beyond}.}
\label{tab:beyond}
\footnotesize
\setlength{\tabcolsep}{2.2pt}
\begin{tabular}{lcccc}
\toprule
Setting & Always & Baseline & Oracle & \ours{}\\
\midrule
ImageNet-R, ResNet-50 & 32.5 & 6.9 / 2.42 & 3.96 & 5.0 / \textbf{4.53}\\
ImageNet-V2, ResNet-50 & 94.8 & 5.2 / 0.02 & 0.65 & 3.6 / \textbf{0.14}\\
DomainNet-126, ResNet-50 & 51.7 & 3.6 / 0.20 & 0.88 & 5.7 / \textbf{1.76}\\
Census, MLP & 60.6 & 6.2 / 0.04 & 0.57 & 6.6 / \textbf{0.26}\\
ImageNet-R, CLIP & 40.4 & 9.8 / 0.28 & 2.07 & \bad{22.1} / \textbf{0.94}\\
ImageNet-V2, CLIP & 61.5 & 9.4 / 0.00 & 0.88 & 3.6 / \textbf{0.19}\\
DomainNet-126, CLIP & 50.9 & 6.9 / 0.47 & 1.06 & \bad{16.0} / \textbf{0.75}\\
ImageNet-C, ViT-B/16 & 2.7 & 2.2 / 6.01 & 6.39 & 0.0 / \textbf{6.97}\\
CIFAR-10-C, batch size 1 & 51.7 & 5.7 / 1.10 & 3.24 & 7.2 / \textbf{5.60}\\
CIFAR-10-C, continual & 17.4 & 8.8 / 15.40 & 17.00 & 1.5 / \textbf{18.61}\\
\bottomrule
\end{tabular}
\vspace{-0.6em}
\end{table}
Seven further experiments were registered before their data were downloaded or their worlds built, census data before any rule was evaluated (\cref{S-app:beyond}): ImageNet-R \citep{hendrycks2021many} (15 rendition types), ImageNet-V2 \citep{recht2019imagenet} (three test sets) and DomainNet-126 \citep{peng2019moment,saito2019semi} (clipart, painting, sketch; ROID \citep{marsden2024universal} and RMT \citep{dobler2023robust} added) with ResNet-50; census income \citep{ding2021retiring} with an MLP (\cref{S-app:acs}); ImageNet-C with a ViT-B/16 \citep{dosovitskiy2021image}; CIFAR-10-C with one image per update; and continual streams in which every update passes through all 15 corruptions without reset, each segment a domain (80 streams; RDumb \citep{press2023rdumb} added). A held-out row tests each group (rendition, test set, domain, census division or corruption) in turn.

On natural shifts always adapting harms 32--95\% of the held-out domains; \ours{} keeps the harm rate at 3.6--6.6\%, gains more than the best baseline in every row of \cref{tab:beyond}, and more than the oracle on ImageNet-R and DomainNet-126. Where $f_0$ is near its best (ImageNet-V2) or every update hurts (census), the gains are small: 0.14 and 0.26 points. With a ViT, single images and continual streams \ours{} stays at 0.0--7.2\% and exceeds the oracle by 0.6--2.4 points. In random splits at $N=64$ ($N=60$ for streams) its harm rate is 0.1--5.3\% in all ten settings, as \cref{thm:conformal} predicts.

\emph{Zero-shot CLIP} ViT-B/16 \citep{radford2021learning} as $f_0$ breaks this pattern on held-out groups (22.1\% on ImageNet-R, 16.0\% on DomainNet-126), although its random splits at $N=64$ stay at 4.3--5.3\%. The harm sits where CLIP is weakest: with embroidery held out \ours{} loses 12.4 points on average, on the other 14 renditions it gains 0.3--3.6. A held-out group is not exchangeable with the labelled ones, and here the learned split of the flips does not carry over.

\paragraph{Ablations.} On ImageNet-C at $N=160$, any $t\in[-0.2,0]$, $\kappa\in[0,0.75]$ and $M\in\{2,5,10\}$ gives 16.6--17.0 points at harm $\le0.4\%$; only $\kappa=1$ drops to 15.6. Self-tuning is never more than 0.3 points below the fixed rule and adds up to 3.3 points on streams.

\section{Related work}\label{sec:related}
\paragraph{Model-update auditing.} That two classifiers differ only on their discordant predictions goes back to McNemar \citep{mcnemar1947note}; without labels the split of the disagreements is not identified \citep{fernandez2026disagreement}. \citet{balachandran2026pay} audit updates by labelling only disagreements; their zero-label tier certifies non-regression when disagreement is negligible, and a zero-label test cannot certify a useful update \citep{usama2026where}. Backward-compatible updates measure flip rates with labels \citep{bansal2019updates,yan2021positive}; per-sample fallbacks \citep{trauble2021backward,sheng2026universal} and parameter-space certificates \citep{elmecker2026provably} give no guarantee on the net gain, unlike SPIBB for policies \citep{laroche2019safe}.
\paragraph{When to adapt.} Which TTA choices are identifiable from unlabelled evidence is formalised by \citet{jhawar2026identifiable}, and label-free hyperparameter selection is unreliable \citep{cygert2024realistic}. Gates per case \citep{wang2026fragmentation}, by source reliability \citep{singh2026reliability} or on a calibration window \citep{rehan2026forge} carry no certified gain; \citet{wakayama2026decision} decide when to adapt in test-time training. \citet{ariq2026certifying} certify whether to adapt with a PAC-Bayes bound and report that it rejects every Tent run on CIFAR-10-C and ImageNet-C, where our rule still deploys. PORTAL \citep{zhang2026portal} needs a few labelled disagreements; risk monitoring \citep{schirmer2025monitoring} detects degradation after the fact.
\paragraph{Selective prediction and deferral.} Selective classifiers abstain \citep{geifman2017selective}, learning to defer routes inputs to an expert \citep{madras2018predict,mozannar2020consistent}, and gated fusion learns when to keep an old model's prediction \citep{lai2023improving}. Unlike these, \ours{} learns its gate on other domains and bounds the chance of being worse on a new one.
\paragraph{Conformal risk control.} Our calibration is split conformal prediction \citep{vovk2005algorithmic} over domains; LTT \citep{angelopoulos2021learn} and conformal risk control \citep{angelopoulos2024conformal} use the same exchangeability. Inside an adapting stream it fails \citep{han2026premise}; we calibrate across domains. Reweighting for label shift \citep{podkopaev2021distribution} did not repair our prior-shift failure; calibrating on skewed domains did, and robust calibration \citep{cauchois2024robust} trades power for shift.

\section{Limitations and conclusion}
The guarantee is marginal over domains drawn like the calibration domains and can fail badly when they are not; it concerns the batch the update was fitted on. The labelled shift domains must exercise the updates as the test shift does: synthetic corruptions do not guarantee safety on natural shifts (\cref{S-app:transfer}), and for zero-shot CLIP the other renditions do not cover one on which it is weak. Cost grows with the menu, though a three-update menu keeps most of the gain. On tabular data and mild natural shifts the gains, though safe, are small. In practice, labelled shift domains should resemble the expected shifts, including skewed class priors. Within these limits, gating flips point by point turns a safety check into a source of accuracy: on every corruption benchmark we tried and on ImageNet-R and DomainNet-126, \ours{} beats any whole update chosen with hindsight.

\bibliographystyle{plainnat}
\input{refs.tex}

\clearpage
\newgeometry{textwidth=6.5in,textheight=9in,twocolumn=false}
\onecolumn
\setcounter{table}{0}\setcounter{figure}{0}\setcounter{theorem}{0}
\renewcommand{\thetheorem}{S\arabic{theorem}}\renewcommand{\theHtheorem}{S\arabic{theorem}}
\renewcommand{\thetable}{S\arabic{table}}\renewcommand{\theHtable}{S\arabic{table}}
\renewcommand{\thefigure}{S\arabic{figure}}\renewcommand{\theHfigure}{S\arabic{figure}}
\begin{center}{\large\bfseries Appendix}\end{center}
Numbers with an ``S'' refer to this appendix; all others refer to the main text. In the tables, a dash in place of an oracle's harm rate means that it is zero by construction: an oracle keeps $f_0$ when no update helps.

\appendix
\section{Proofs}\label{S-app:proofs}
\paragraph{Proof of Proposition~\ref{prop:local}.} Off $D_a$ both models predict the same label, so the indicators cancel. On $D_a$ the labels $Y_i=f_a(X_i)$ and $Y_i=f_0(X_i)$ are both admissible and give $h_i=+1$ and $h_i=-1$. \hfill$\square$

\paragraph{Proof of \cref{thm:sharp}.} $\E_q[h]=\sum_zr(z)\rho(z)z/\sum_zr(z)\rho(z)$ is linear-fractional in $\rho$ over a box, so its extrema are attained at vertices \citep{charnes1962programming}. An exchange argument puts weight $\G$ on $z=-1$ and $\G^{-1}$ on $z=+1$ at the minimum; the weight on $z=0$ only rescales the denominator, and its optimal value is set by the sign of the numerator. Concretely, $\partial\E_q[h]/\partial\rho(+1)=p_+(2\rho(-1)p_-+\rho(0)p_0)/D^2\ge0$ and $\partial\E_q[h]/\partial\rho(-1)=-p_-(2\rho(+1)p_++\rho(0)p_0)/D^2\le0$, with $D$ the denominator, so the minimum has $\rho(+1)=\G^{-1}$, $\rho(-1)=\G$, and the maximum $\rho(+1)=\G$, $\rho(-1)=\G^{-1}$, which is the minimum with $\G$ replaced by $\G^{-1}$; hence $\Delta^+_\G=\Delta^-_{1/\G}$. For $\G<1$ the same identity defines $\Delta^-_\G$ as an optimistic bound, which is how the calibration grid extends below one; $\Delta^-_\G$ is continuous and non-increasing in $\G$ on $(0,\infty)$. We checked both ends numerically against vertex enumeration on 20,000 random $(r,\G)$ (maximum error $5\times10^{-16}$). Corollary~\ref{cor:odds} follows because the sign of $\Delta^-_\G$ is that of $p_+/\G-\G p_-$. \hfill$\square$

\begin{lemma}[Worst case over a confidence region]\label{S-lem:mono}
$\Delta^-_\G$ decreases when mass moves from $p_+$ to $p_0$ or from $p_0$ to $p_-$. Hence over $\{p_+\ge L_+,\;p_-\le U_-\}$ its minimum is attained at $p_+=L_+$, $p_-=\min(U_-,1-L_+)$.
\end{lemma}
\begin{proof}
Write $\Delta^-=N/M$ with $N=p_+/\G-\G p_-$ and $M=p_+/\G+\G p_-+c\,p_0\ge|N|$. Moving $\varepsilon$ from $p_+$ to $p_0$ lowers $N$ by $\varepsilon/\G$ and changes $M$ by $\varepsilon(c-1/\G)\ge0$, so $N/M$ decreases. Moving $\varepsilon$ from $p_0$ to $p_-$ gives $(N-\G\varepsilon)/(M+(\G-c)\varepsilon)\le N/M$ iff $-\G M\le N(\G-c)$, which holds because $N\ge-M$ and $0\le\G-c\le\G$. $\Delta^-$ is continuous where $c$ switches, since $N=0$ there.
\end{proof}

Theorems \ref{S-thm:valid} and \ref{S-thm:optimal} use three assumptions. Strata $s=1,\dots,K$ are a label-free partition of flip points, and $r_s$ is the population law of $h$ on reference flips of stratum $s$.
\begin{itemize}\setlength\itemsep{0pt}
\item[(A1)] \Cref{ass:gamma} holds with $r=r_{s(i)}$ for every target flip $i$.
\item[(A2)] The reference flips of stratum $s$ are i.i.d.\ draws from $r_s$, independent of the target batch and its labels.
\item[(A3)] Given $X_{1:m}$, the target labels, and hence the $h_i$, are independent across $i$.
\end{itemize}
(A3) fails when labels within a batch are dependent, e.g.\ in class-sorted streams. \ours{} does not rely on these theorems: \cref{thm:conformal} needs only exchangeable domains.

\begin{theorem}[Finite-sample certificate]\label{S-thm:valid}
Assume (A1)--(A3). Let $L_+,U_-$ be one-sided Clopper--Pearson bounds \citep{clopper1934use} at level $\delta/(4K)$ per stratum from the reference counts of update $a$, $\ell_s$ the value given by \cref{S-lem:mono}, and $n_s$ the number of target flips of $a$ in stratum $s$. With probability at least $1-\delta$, $G_T(a)\ge\LCB_\G(a)=\frac1m\big(\sum_sn_s\ell_s-\sqrt{2|D_a|\log(2/\delta)}\big)$. Deploying $\hat a=\arg\max_a\LCB_\G(a)$ at $\delta=\alpha/|\A|$ when $\LCB_\G(\hat a)>0$ deploys a harmful update with probability at most $\alpha$.
\end{theorem}
\begin{proof}
The $2K$ Clopper--Pearson bounds at level $\delta/(4K)$ hold jointly with probability at least $1-\delta/2$ by (A2) and a union bound; on this event $r_s$ lies in the region of \cref{S-lem:mono}, so by (A1) and \cref{thm:sharp} $\E[h_i\mid X_{1:m}]\ge\Delta^-_\G(r_{s(i)})\ge\ell_{s(i)}$ for every $i\in D_a$. Given $X_{1:m}$, $D_a$ is fixed, $h_i=0$ off $D_a$, and by (A3) the $h_i$, $i\in D_a$, are independent in $[-1,1]$, so Hoeffding's inequality \citep{hoeffding1963probability} gives $\sum_{i\in D_a}h_i\ge\sum_{i\in D_a}\E[h_i\mid X_{1:m}]-\sqrt{2|D_a|\log(2/\delta)}$ with probability at least $1-\delta/2$. Hence $G_T(a)\ge\LCB_\G(a)$ with probability at least $1-\delta$. At $\delta=\alpha/|\A|$ a union bound over $\A$ makes all certificates hold with probability at least $1-\alpha$; on that event a deployed $\hat a$ has $G_T(\hat a)\ge\LCB_\G(\hat a)>0$.
\end{proof}

\begin{theorem}[Frontier]\label{S-thm:optimal}
Fix the batch $X_{1:m}$ and an update $a$, and let $\bar\Delta^-_\G=\frac1{|D_a|}\sum_{i\in D_a}\Delta^-_\G(r_{s(i)})$.
(i) Under (A1) and (A3), if $\bar\Delta^-_\G<0$, every rule that sees no target labels and deploys a harmful update with probability at most $\alpha$ under every label law allowed by (A1) and (A3) deploys $a$ with probability at most $\alpha+e^{-|D_a|(\bar\Delta^-_\G)^2/2}$.
(ii) Under (A1)--(A3), take a sequence of batches and reference samples with $K$ fixed, $|D_a|\to\infty$, every reference stratum count $\to\infty$ and $\liminf\bar\Delta^-_\G>0$. Then $\Pr\{\LCB_\G(a)>0\}\to1$: the rule of \cref{S-thm:valid} keeps $f_0$ with probability tending to zero, and deploys $a$ or an update with a larger certificate.
\end{theorem}
So the sign of the flip-averaged odds criterion separates updates that no valid label-free rule can deploy reliably from those that a valid rule deploys once flips and reference data are plentiful. As $\G\to\infty$, $\Delta^-_\G\to-1$ wherever $p_->0$, and (i) recovers the non-identifiability of label-free selection.

\paragraph{Proof of \cref{S-thm:optimal}.} (i) The rule sees $X_{1:m}$ and the reference data but no target labels, so given $X_{1:m}$ its probability of deploying $a$ is the same under every label law. Let $q^\star_i$ attain $\Delta^-_\G(r_{s(i)})$ (\cref{thm:sharp}) and draw the labels independently from $q^\star_i$, which (A1) and (A3) allow. Under $q^\star$, $\E\sum_{i\in D_a}h_i=|D_a|\bar\Delta^-_\G<0$, and Hoeffding gives $\Pr_{q^\star}\{G_T(a)>0\}\le e^{-2(|D_a|\bar\Delta^-_\G)^2/(4|D_a|)}=e^{-|D_a|(\bar\Delta^-_\G)^2/2}$. Hence $\Pr\{\text{deploy }a\}\le\Pr_{q^\star}\{\text{deploy }a,G_T(a)\le0\}+\Pr_{q^\star}\{G_T(a)>0\}\le\alpha+e^{-|D_a|(\bar\Delta^-_\G)^2/2}$. (ii) For a fixed level the one-sided Clopper--Pearson bounds converge in probability to $r_s$ as the stratum counts grow, and $\Delta^-_\G$ is continuous in $r$ (\cref{S-lem:mono}), so $\max_s|\ell_s-\Delta^-_\G(r_s)|\to0$ in probability and $\frac1{|D_a|}\sum_sn_s\ell_s\ge\bar\Delta^-_\G-o_p(1)$. The Hoeffding term divided by $|D_a|$ is $\sqrt{2\log(2/\delta)/|D_a|}\to0$. Hence $m\LCB_\G(a)/|D_a|\ge\bar\Delta^-_\G-o_p(1)$, which is eventually positive because $\liminf\bar\Delta^-_\G>0$. Since $\hat a$ maximises $\LCB_\G$, $\LCB_\G(\hat a)\ge\LCB_\G(a)>0$ on this event. \hfill$\square$

\paragraph{Proof of \cref{thm:conformal}.} If no grid point exceeds $\hat\G$ (including $\hat\G=+\infty$), $f_0$ is kept and nothing is deployed. Otherwise, if the rule at $\G'=\min\{\G\in\mathcal G:\G>\hat\G\}$ is harmful on $E_{n+1}$, then $\G'\le S_{n+1}$ by definition of the score, and since $\G'>\hat\G$, $S_{n+1}>\hat\G$. The scores are the same function of exchangeable domains given the reference, so they are exchangeable, and the conformal quantile argument gives $\Pr\{S_{n+1}>\hat\G\}\le\alpha$. No monotonicity in $\G$ is used. \hfill$\square$

\paragraph{Proof of Proposition~\ref{prop:nested}.} The deployed predictor $\hat k$ and hence its realised gain do not depend on $\G$, so it is harmful at every $\G\le e$ or at none. The score is therefore $e$ if $\hat k$ is harmful and $0$ otherwise. The calibrated rule uses $\G'=\min\{\G\in\mathcal G:\G>\hat\G\}$; it deploys $\hat k$ iff $\G'\le e$, and since $S_{n+1}\in\mathcal G\cup\{0\}$ this is harmful iff $S_{n+1}\ge\G'$, i.e.\ iff $S_{n+1}>\hat\G$. The upper bound is \cref{thm:conformal}. If the $n+1$ scores are almost surely distinct, $S_{n+1}$ is at most the $k$-th smallest calibration score, $k=\lceil(n+1)(1-\alpha)\rceil$, iff its rank among the $n+1$ scores is at most $k$, which by exchangeability has probability $k/(n+1)\le1-\alpha+1/(n+1)$; hence $\Pr\{S_{n+1}>\hat\G\}\ge\alpha-1/(n+1)$. Ties only make $S_{n+1}\le\hat\G$ more likely. For \ours{}, $\hat k$ is fixed at $\G=1$ and deployed iff $\tilde L_\G(\hat k)=(1-\kappa)L_\G(f_a)+\kappa L_\G(f_{a|t})>0$ with $\kappa\in[0,1]$, a non-negative combination of sums of $\Delta^-_\G$, which are non-increasing in $\G$; so the deployment set is $\{\G\le e\}$. \hfill$\square$

\paragraph{Self-tuning and safe mode.} The tuned pair $(t,\kappa)$ is a function of the reference domains only. Conditional on $\R$ the calibration and test domains remain exchangeable and the rule is a fixed $\G$-indexed rule, so \cref{thm:conformal} applies. Safe mode only replaces some deployments by keeping $f_0$, which is not a deployment, and its decision is a function of label-free features; the event of a harmful deployment can only shrink, so its probability stays at most $\alpha$.

\section{Experimental details}\label{S-app:details}

\paragraph{Safe mode.} The domain features are $\log_2$ batch size, the entropy of the predicted-label histogram of $f_0$ and (averaged) of the updates, the mean confidence of $f_0$, and the mean flip rate. They are standardised on the reference domains; the Gaussian-kernel bandwidth is three times the median nearest-neighbour distance among reference domains, and $f_0$ is kept when the kernel mass of the calibration domains is below 3.

\paragraph{Updates.} Gradient-based updates adapt the affine parameters of the normalisation layers. On CIFAR, Tent, Tent-hi and PL use Adam with learning rates $10^{-3}$, $2\cdot10^{-2}$ and $5\cdot10^{-3}$, and EATA, SAR and DeYO use SGD with $5\cdot10^{-3}$, $5\cdot10^{-3}$ and $10^{-3}$. On ImageNet-C all use SGD with momentum 0.9 at the rates of the original papers ($2.5\cdot10^{-4}$ at batch size 64, $2.5\cdot10^{-3}$ for Tent-hi), scaled linearly with the batch size. The learning-rate menu uses Tent at $10^{-4},10^{-3},10^{-2}$ and EATA and SAR at $10^{-3},5\cdot10^{-3},2.5\cdot10^{-2}$ on CIFAR, and $0.1\times$, $1\times$ and $10\times$ the ImageNet rates on ImageNet-C. All updates adapt online over the batches of a domain and are evaluated on the same batches (transductive gain). The CIFAR-100 ResNet-26 was trained for 200 epochs (SGD with Nesterov momentum, cosine schedule, weight decay $5\cdot10^{-4}$, seed 0).

\paragraph{Splits.} Seen protocol: for each $N$, 20 random draws of $N$ labelled domains, half reference and half calibration; the remaining $300-N$ domains are test domains. Held-out protocol: each of the 15 corruption types in turn provides the 20 test domains; the other 280 domains are split into 140 reference and 140 calibration domains, two random splits per type. Stress tests: reference and calibration domains from the source condition (split evenly), test domains from the target condition, 5 splits. Reference domains are split into 5 folds for out-of-fold encoding and self-tuning.

\paragraph{Baselines.} The accuracy proxies are computed for $f_0$ and every update, and the decision uses the update with the largest proxy difference to $f_0$. AETTA follows the authors' code (10 dropout forward passes per batch, dropout after each ResNet stage, rate 0.4, 0.3 and 0.2 for 10, 100 and 1000 classes). COT uses the optimal-transport cost to a uniform source label distribution, MaNo the normalised $L_4$ matrix norm of the logits, and the nuclear norm the normalised nuclear norm of the softmax matrix. Conformal versions use the smallest threshold that blocks the harmful updates of all but an $\alpha$ fraction of calibration domains; LTT versions use the fixed-sequence binomial test with $\alpha=\delta=0.1$; plug-in versions deploy whenever the proxy predicts a gain.

\section{Registered criteria}\label{S-app:prereg}
The protocol registered twelve criteria before any CIFAR-100-C or ImageNet-C result was computed and judges them on these two benchmarks only; CIFAR-10-C is development data, and its checks are listed separately and not counted. Criteria 8--10 (larger models, continual streams, natural shifts) were replaced by the separate protocols of the experiments in \cref{sec:beyond}, judged in \cref{S-tab:prereg2}. Criteria 4b, 6 and 7 are evaluated on the fixed nested rule ($t=-0.1$, $\kappa=0.5$), because the support check, the sensitivity sweep and group-wise calibration are implemented for that rule only; the protocol registers it as the control.

\begin{center}\small
\begin{tabular}{p{0.70\linewidth}cc}
\toprule
Criterion (CIFAR-100-C and ImageNet-C) & checks & passed\\
\midrule
1. Harm $\le10\%$ and gain $\ge$ CAG-blend $-0.1$ at $N\in\{64,160,240\}$ and held out; $+1$ point at $N=160$ & 10 & 10\\
2. At $N=160$, at least 1 point above the best external rule with harm $\le12\%$ & 2 & 2\\
3. Streams at $N=160$: harm $\le10\%$, gain $\ge$ CAG-blend & 4 & 4\\
4a. Prediction: under uniform$\to$skewed priors some rule without support check harms $>30\%$ & 4 & 2\\
4b. With the support check ($\beta=0.05$) harm $\le15\%$ under uniform$\to$skewed priors & 4 & 4\\
5a. Prediction: on some learning-rate menu an unthresholded selection harms $>30\%$ & 1 & 1\\
5b. Learning-rate menus: harm $\le10\%$, gain $\ge$ CAG-blend $-0.1$ & 8 & 8\\
6. Sensitivity at $N=160$ ($t\in[-0.2,0]$, $\kappa\in[0.25,0.75]$, $M\in[5,20]$): gain within 1 point, harm $\le12\%$ & 4 & 4\\
7. Calibration within batch-size groups at $N=160$: worst group $\le12\%$, at most 1 point lost & 4 & 4\\
11. Self-tuning: harm $\le10\%$, gain $\ge$ fixed rule $-0.3$ & 12 & 12\\
12. Safe mode: harm $\le10\%$ under prior and batch shifts & 6 & 6\\
12. Safe mode: costs at most 1 point at $N=160$ & 2 & 0\\
\midrule
Total & 61 & 57\\
\midrule
CIFAR-10-C, reported only (criteria 3, 5b, 11) & 12 & 12\\
\bottomrule
\end{tabular}
\end{center}
Two failures are the in-distribution cost of safe mode (1.5 points on CIFAR-100-C and 2.0 on ImageNet-C), which is why safe mode is off by default. The other two are predictions that did not hold: on ImageNet-C no rule exceeds 30\% harm under the prior shift (largest 8.0\% and 12.7\%), because the shift does not change how flips behave there (\cref{sec:shift}).

\paragraph{Later experiments.} Each experiment of \cref{sec:beyond} has its own protocol, written before its data were downloaded (before its worlds were built for the ViT and the continual streams) and judged with the frozen code at $\alpha=0.1$ (\cref{S-tab:prereg2}). ``Final method'' is self-tuned \ours{}; ``best external'' is the best label-free baseline with harm $\le12\%$.

\begin{table}[h]
\centering\small
\caption{Registered criteria of the later experiments. Checks are counted per split type and dataset.}
\label{S-tab:prereg2}
\begin{tabular}{p{0.70\linewidth}cc}
\toprule
Experiment and criteria & checks & passed\\
\midrule
ImageNet-C, ViT-B/16: harm $\le10\%$ and gain $\ge$ CAG-blend $-0.1$ at $N\in\{64,160\}$ and held out; gain $\ge$ best external at $N=160$ and held out; harm $\le10\%$ under batch 16$\to$128 and low$\to$high severity; safe mode $\le10\%$ under the prior and both batch shifts & 10 & 10\\
CIFAR-10-C, batch size 1: held out harm $\le10\%$ and gain $\ge$ CAG-blend $-0.1$; $N\in\{64,160\}$ harm $\le10\%$; held out gain $\ge$ best external & 4 & 4\\
ImageNet-R, ResNet-50: as for batch size 1, plus transfer from ImageNet-C harm $\le10\%$ & 5 & 4\\
ImageNet-V2, ResNet-50: as ImageNet-R, with $N=64$ only & 4 & 3\\
DomainNet-126, ResNet-50: held out as above, $N=64$ harm $\le10\%$ & 3 & 3\\
Zero-shot CLIP: held out harm $\le10\%$ and gain $\ge$ CAG-blend $-0.1$ on each of three datasets; $N=64$ harm $\le10\%$ on each; gain $\ge$ best external on at least two & 7 & 5\\
Continual streams (criteria 1--2 on CIFAR-10-C; ImageNet-C and criterion 3 not evaluated) & 2 & 2\\
Census income (ACS; \cref{S-app:acs}) & 12 & 10\\
\midrule
Total & 47 & 41\\
\bottomrule
\end{tabular}
\end{table}
The six failures: transfer from ImageNet-C to ImageNet-R (harm 29.5\%) and to ImageNet-V2 (69.2\%); CLIP held out on ImageNet-R (22.1\%) and DomainNet-126 (16.0\%); and the census batch 16$\to$128 and class-prior shifts (\cref{S-app:acs}). Three continual checks were not evaluated: after both world sets were built and before any rule result of either was computed, we evaluated CIFAR-10-C only, for compute; the ImageNet-C streams (600 domains, mean $f_0$ accuracy 0.293) remain unevaluated.

Predictions that did not hold (not criteria): with the ViT, \ours{} is 0.9 points rather than 1 point above the best external method at $N=160$ when plug-in baselines are counted (1.1 points against conformal and LTT baselines only); CLIP is not helped less than the ResNet-50 on DomainNet-126 (oracle 1.06 against 0.88); on ImageNet-R and ImageNet-V2 transfer the rule deploys everywhere instead of abstaining; and in continual streams RDumb, ROID and RMT do not lose less accuracy than Tent and EATA, which lose none (first to last third of the stream: Tent $+0.5$, EATA $+0.2$, RMT $+1.4$, RDumb $-0.1$, ROID $-4.6$ points), while Tent-hi ($-11.0$) and pseudo-labelling ($-23.4$) collapse as predicted.

\section{Additional results}\label{S-app:extra}
\begin{figure}[h]
\centering
\includegraphics[width=\textwidth]{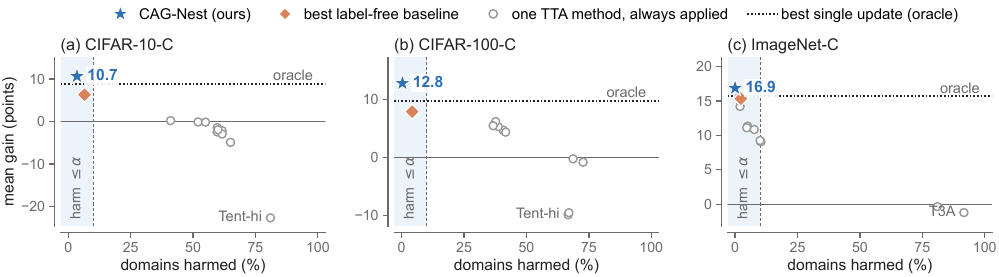}
\vspace{-0.5em}
\caption{\textbf{Adapting always is a gamble; calibrated point-wise adaptation is not.} Each grey dot is one TTA method applied to all 300 domains of a benchmark (x: share of domains where it lowers accuracy; y: mean accuracy gain). Coloured markers are deployment rules on held-out corruption types at $\alpha=0.1$ (shaded: harm rate below $\alpha$). \ours{} stays in the shaded band and beats the best whole method chosen with target labels (dotted), because it applies an update only to flips expected to be corrections.}
\label{S-fig:teaser}
\end{figure}

\begin{figure}[h]
\centering
\includegraphics[width=\textwidth]{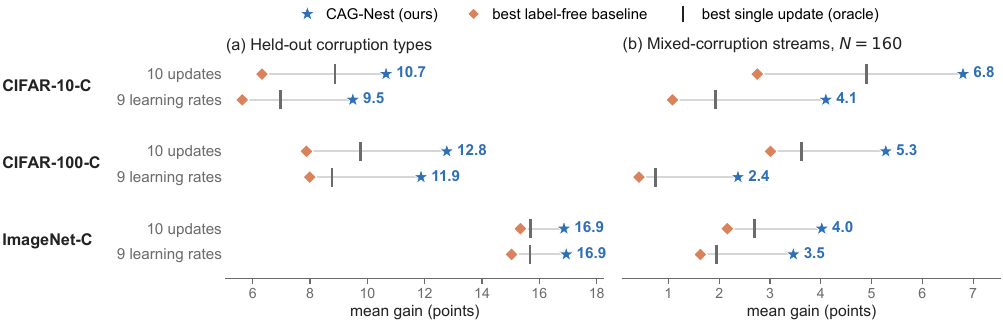}
\vspace{-0.5em}
\caption{\textbf{Gain against the best baseline and the oracle.} Left: held-out corruption types (\cref{tab:main}). Right: mixed-corruption streams, $N=160$ (\cref{tab:wild}). Harm rates of \ours{} are 0.0--6.7\% (left) and 0.4--8.8\% (right).}
\label{S-fig:main}
\end{figure}

\begin{table}[h]
\centering\footnotesize
\caption{Held-out corruption types with all rule variants (30 splits per column, $\alpha=0.1$). Harm (\%) / gain (points). CAG (strata) uses the stratified law only; CAG-blend is the registered comparison rule; the fixed rule uses $t=-0.1$, $\kappa=0.5$ without self-tuning.}
\label{S-tab:heldoutall}
\setlength{\tabcolsep}{4pt}
\begin{tabular}{lcccccc}
\toprule
& \multicolumn{2}{c}{CIFAR-10-C} & \multicolumn{2}{c}{CIFAR-100-C} & \multicolumn{2}{c}{ImageNet-C}\\
\cmidrule(lr){2-3}\cmidrule(lr){4-5}\cmidrule(lr){6-7}
Rule & 10 methods & 9 learning rates & 10 methods & 9 learning rates & 10 methods & 9 learning rates\\
\midrule
\input{tables/supp/std_heldout.tex} 
\bottomrule
\end{tabular}
\end{table}

\begin{table}[h]
\centering\footnotesize
\caption{Mixed-corruption streams with all rule variants, $N=160$ (20 splits). Harm (\%) / gain (points).}
\label{S-tab:wildall}
\setlength{\tabcolsep}{4pt}
\begin{tabular}{lcccccc}
\toprule
& \multicolumn{2}{c}{CIFAR-10-C streams} & \multicolumn{2}{c}{CIFAR-100-C streams} & \multicolumn{2}{c}{ImageNet-C streams}\\
\cmidrule(lr){2-3}\cmidrule(lr){4-5}\cmidrule(lr){6-7}
Rule & 10 methods & 9 learning rates & 10 methods & 9 learning rates & 10 methods & 9 learning rates\\
\midrule
\input{tables/supp/wild_n160.tex} 
\bottomrule
\end{tabular}
\end{table}

\begin{table}[h]
\centering\footnotesize
\caption{Seen protocol, $N=160$ (20 splits). Harm (\%) / gain (points).}
\setlength{\tabcolsep}{4pt}
\begin{tabular}{lcccccc}
\toprule
& \multicolumn{2}{c}{CIFAR-10-C} & \multicolumn{2}{c}{CIFAR-100-C} & \multicolumn{2}{c}{ImageNet-C}\\
\cmidrule(lr){2-3}\cmidrule(lr){4-5}\cmidrule(lr){6-7}
Rule & 10 methods & 9 learning rates & 10 methods & 9 learning rates & 10 methods & 9 learning rates\\
\midrule
\input{tables/supp/std_n160.tex} 
\bottomrule
\end{tabular}
\end{table}

\begin{table}[h]
\centering\footnotesize
\caption{Seen protocol, $N=64$ (20 splits). Harm (\%) / gain (points).}
\setlength{\tabcolsep}{4pt}
\begin{tabular}{lcccccc}
\toprule
& \multicolumn{2}{c}{CIFAR-10-C} & \multicolumn{2}{c}{CIFAR-100-C} & \multicolumn{2}{c}{ImageNet-C}\\
\cmidrule(lr){2-3}\cmidrule(lr){4-5}\cmidrule(lr){6-7}
Rule & 10 methods & 9 learning rates & 10 methods & 9 learning rates & 10 methods & 9 learning rates\\
\midrule
\input{tables/supp/std_n64.tex} 
\bottomrule
\end{tabular}
\end{table}

\begin{table}[h]
\centering\footnotesize
\caption{Reference rules that need no calibration, on all 300 domains of each benchmark (top: corruption grids; bottom: streams). Harm (\%) / gain (points). The oracles use the test labels: the best whole update; one update restricted to its corrections (the ceiling for a gated candidate $f_{a|t}$); a point counted as correct if $f_0$ or any update is. Vote and confidence rules are label-free and always deployed. A/B tests label $k$ random points of the domain (20 draws) and deploy the update with the best estimated gain if a one-sided exact sign test on the labelled discordant points rejects at $\alpha/|\A|$, or, for the point estimate, whenever that gain is positive.}
\label{S-tab:worldref}
\setlength{\tabcolsep}{4pt}
\begin{tabular}{lcccccc}
\toprule
& \multicolumn{2}{c}{CIFAR-10-C} & \multicolumn{2}{c}{CIFAR-100-C} & \multicolumn{2}{c}{ImageNet-C}\\
\cmidrule(lr){2-3}\cmidrule(lr){4-5}\cmidrule(lr){6-7}
Rule & 10 methods & 9 learning rates & 10 methods & 9 learning rates & 10 methods & 9 learning rates\\
\midrule
\input{tables/supp/world_ref_std.tex} 
\midrule
\multicolumn{7}{l}{\emph{Mixed-corruption streams}}\\
\input{tables/supp/world_ref_wild.tex} 
\bottomrule
\end{tabular}
\end{table}

\begin{table}[h]
\centering\footnotesize
\caption{Stress tests (5 splits each): calibrate on the source condition, test on the target condition. Harm (\%) / gain (points). The baseline is the best one on held-out corruption types for that setting.}
\label{S-tab:shift}
\setlength{\tabcolsep}{4pt}
\begin{tabular}{llcc>{\columncolor{oursbg}}ccc}
\toprule
Setting & Shift & Best baseline & CAG-blend & \ours & \ours, safe mode & Oracle\\
\midrule
\input{tables/supp/shift.tex} 
\bottomrule
\end{tabular}
\end{table}

\section{Natural shifts, other models and streams}\label{S-app:beyond}
\paragraph{Worlds.} A world is one domain with the predictions of $f_0$ and of every update on it, as in \cref{sec:exp}; class priors are uniform or Dirichlet(0.4)-skewed, and draws, priors and batch sizes are crossed. ImageNet-R: per rendition type 4 draws of 250 images $\times$ 2 priors $\times$ batch size $\{16,128\}$ (16 domains, 240 in all); torchvision ResNet-50 with its head restricted to the 200 ImageNet-R classes ($f_0$ accuracy 0.333). ImageNet-V2: per test set 8 draws of 250 images, same priors and batch sizes (32 domains, 96 in all; $f_0$ 0.707). DomainNet-126: per target domain 12 draws of 500 images $\times$ 2 priors $\times$ batch size $\{16,64\}$ (48 domains, 144 in all); a ResNet-50 fine-tuned on 90\% of the real domain (validation accuracy 0.906; $f_0$ 0.545). The image menus use the ImageNet learning rates scaled by the batch size, not tuned. CLIP: the same images and domain keys with zero-shot ViT-B/16, prompt ``a photo of a \{class\}.'' ($f_0$ 0.666, 0.641 and 0.803); LayerNorm parameters of the image tower are adapted (CoTTA and RMT update all its weights), and BN is dropped from the menu (11 updates). ImageNet-C with ViT-B/16: the 300 domains of the main experiments with torchvision's ViT-B/16 and nine updates (no BN), learning rates as in SAR and DeYO for ViT-B/16. CIFAR-10-C with batch size 1: 15 corruptions $\times$ 5 severities $\times$ 2 priors $\times$ 2 draws of 1000 images ($f_0$ 0.682); every update adapts on and predicts one image, with the previous image added to the batch where batch statistics are needed, and learning rates divided by 16. Continual: 80 streams on CIFAR-10-C (ResNet-20, $f_0$ 0.598), each visiting the 15 corruptions once in its own random order with 1024 images per corruption, at severity 3 or 5 and batch size 16 or 64; every update runs over the whole stream without reset, and a domain is one corruption segment with the predictions made while passing through it. Seen splits label 4 or 10 whole streams ($N=60$ or $150$) and test on the others; held out, one corruption is tested and the others are labelled, so the same streams appear on both sides and the split is a stress test. ROID and RMT are our re-implementations from the papers' descriptions, RDumb is EATA reset every 100 batches. Transfer: the 300 ImageNet-C domains of the ResNet-50 are labelled (reference and calibration) and every ImageNet-R or ImageNet-V2 domain is tested, 5 splits.

\begin{table}[h]
\centering\footnotesize
\caption{\textbf{All later experiments}, $\alpha=0.1$: harm (\%) / gain (points); number of splits in brackets. Always: update best on calibration. Best baseline: best label-free baseline with harm $\le12\%$ (c conformal, L LTT; LS learned selector, Dis2 disagreement-discrepancy critic, NN nuclear norm). Dep.: share of test domains on which \ours{} deploys an update (\%). Oracle: best single update chosen with test labels.}
\label{S-tab:beyond}
\setlength{\tabcolsep}{3pt}
\begin{tabular}{llccccccc}
\toprule
Setting & Split & Always & Best baseline & CAG-blend & \ours{} & Dep. & Safe mode & Oracle\\
\midrule
\input{tables/supp/beyond_all.tex} 
\bottomrule
\end{tabular}
\end{table}

\paragraph{Always adapting.} Applied to every domain, every update except LAME and T3A lowers accuracy on 84--99\% of the DomainNet-126 domains (RMT 99.3\%, mean $-9.6$ points); with batch size 1 BN and the entropy-based updates lower it on 83--94\% of the CIFAR-10-C domains; with CLIP, RMT harms 97.9--100\% of the domains of each dataset. On ImageNet-V2, seven updates lower accuracy on 90\% of the batch-16 domains and on 52--54\% of the batch-128 ones.

\paragraph{Where CLIP fails.} Held-out harm of CLIP is concentrated on the groups where $f_0$ is weakest. On ImageNet-R, with embroidery held out \ours{} lowers accuracy by 12.35 points on average; with any other rendition type held out it gains 0.34 to 3.56 points. On DomainNet-126 the sketch domain carries the harm. The random splits of the same worlds stay at 2.9--5.5\% harm, and the ResNet-50 held out on the same groups stays at 5.0--5.7\%. Safe mode lowers the held-out harm only slightly (18.1\% and 15.6\%), because the weak groups do not look unusual in its domain features. We report this as a failure of the method: the learned split of the flips into corrections and errors on the other groups does not carry over to a group on which the zero-shot classifier is weak, and conformal calibration cannot repair what exchangeability does not cover.

\subsection{Calibrating on corruptions, testing on natural shifts}\label{S-app:transfer}
The ImageNet-R and ImageNet-V2 protocols registered a transfer test: the 300 ImageNet-C domains of the ResNet-50 are labelled (reference and calibration domains), and every natural domain is tested (5 splits; last rows of \cref{S-tab:beyond}). The criterion, harm $\le10\%$, fails on both. \ours{} deploys on every test domain and harms 29.5\% of the ImageNet-R domains at a gain of 2.07 points and 69.2\% of the ImageNet-V2 domains at $-0.66$; CAG-blend harms 37.1\% and 72.1\%, always deploying the update best on calibration 35.0\% and 76.0\%, and every label-free baseline that deploys harms at least 28\% and 74\%. Safe mode finds every natural domain unlike all corruption domains and keeps $f_0$ on all of them (harm 0, gain 0), which is safe but gives up the 4.5 and 0.14 points that \ours{} gains when other natural groups are labelled. Corruptions change how the flips of an update behave differently from renditions or a new test set, so the learned split and the calibrated level do not carry over. Labelled shift domains should therefore come from shifts like those expected at deployment; with 20 to 64 labelled natural domains drawn from all groups \ours{} already keeps the harm rate at 1.4--5.2\% (\cref{S-tab:beyond}, $N=20$ and $N=64$ rows), and safe mode's abstention on every test domain is a usable warning that they are missing.

\paragraph{Continual streams.} Over the stream Tent-hi falls from 0.221 to 0.111 accuracy and pseudo-labelling from 0.597 to 0.362 (first to last third), while CoTTA and RMT stay above 0.73. \ours{} picks updates per segment, so it profits from the updates that keep improving and avoids those that collapse: 18.6 points, 1.6 above the best single update chosen with labels, at harm 1.5\%. The pair-point variants $M\ne10$ of the sensitivity analysis were not computed for these streams (disk quota; registered change).

\section{Census income}\label{S-app:acs}
\begin{table}[h]
\centering
\caption{\textbf{Census income} (ACS, $\alpha=0.1$): harm (\%) / gain (points). Always adapt: update best on calibration; best baseline: learned selector (best with harm $\le12\%$).}
\label{S-tab:acs}
\small
\begin{tabular}{lccc}
\toprule
Rule & $N=64$ & $N=160$ & held out\\
\midrule
Always adapt & 61.0 / $-$0.55 & 59.2 / $-$0.52 & 60.6 / $-$0.51\\
Best baseline & 5.0 / 0.02 & 7.8 / 0.07 & 6.2 / 0.04\\
\ours{} (ours) & 3.7 / \textbf{0.10} & 3.1 / \textbf{0.08} & 6.6 / \textbf{0.26}\\
\midrule
\refc{Oracle single update} & \refc{-- / 0.61} & \refc{-- / 0.61} & \refc{-- / 0.57}\\
\bottomrule
\end{tabular}
\end{table}
We built a reduced ACSIncome task \citep{ding2021retiring} from the 2014, 2016 and 2018 census microdata: predict income above \$50{,}000 from 100 one-hot and numeric features with a three-layer MLP with batch normalisation trained on California 2014 (79.1\% accuracy on the target domains). Each of the 300 domains is one other state (50 including DC) in one year with batch size 16 or 128 and 1000 persons. The menu has ten updates: the nine image methods without DeYO, with Gaussian noise as CoTTA's augmentation, plus EM prior correction \citep{saerens2002adjusting}. We registered the criteria before evaluating any rule and report $N\in\{64,160\}$ (10 splits) and each of the nine census divisions held out in turn.

Always deploying the update best on calibration harms 59--61\% of the domains, and every update lowers mean accuracy. \ours{} avoids almost all of this harm (3.1--6.6\%) and gains everywhere, above every baseline, but the gains are small (0.08--0.26 points, against 0.57--0.61 for the oracle), and at $N=160$ it ties the best baseline. The stress tests (3 splits each) partly differ from images: a new year leaves the harm rate at 6.3\% and batch 128$\to$16 at 0.7\%, but batch 16$\to$128 raises it to 16.7\% (safe mode: 0.0\%), and calibrating on low-income states and testing on high-income ones, a class-prior shift, raises it to 34\%, which safe mode does not catch (32.7\%). Ten of twelve registered checks pass; the two failures are these shifts.

\section{Number of labelled domains}\label{S-app:ndom}
\begin{figure}[h]
\centering
\includegraphics[width=\textwidth]{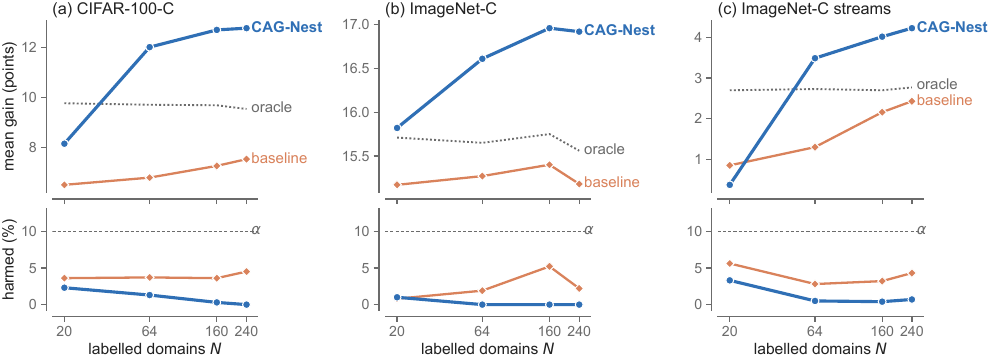}
\vspace{-1.5em}
\caption{\textbf{Number of labelled domains.} Mean gain (top) and harm rate (bottom) against $N$, 20 splits per point, $\alpha=0.1$ (dashed). The dotted line is the oracle single update.}
\label{S-fig:ndom}
\end{figure}
With $N=20$ labelled domains \ours{} still beats the best baseline in every setting except ImageNet-C streams (0.37 against 0.85 points).

\section{Score ablation and split-level statistics}\label{S-app:ablation}
\begin{table}[h]
\centering
\caption{\textbf{Which score?} Harm (\%) / gain (points) at $\alpha=0.1$ with the same point law and gate. No $\G$: deploy the candidate with the largest expected gain when it exceeds a threshold, calibrated as in \cref{thm:conformal} or fixed at zero. C10/C100: CIFAR-10-C/CIFAR-100-C. Confidence intervals and split statistics in \cref{S-tab:ablation}.}
\label{S-tab:score}
\small
\begin{tabular}{lccc}
\toprule
Setting & \ours{} & no $\G$, calib. & no $\G$, uncalib.\\
\midrule
\input{tables/supp/score_ablation_main.tex} 
\bottomrule
\end{tabular}
\end{table}

\Cref{S-tab:ablation} compares \ours{} with two rules that keep its point law, its gated candidates and its tuned $(t,\kappa)$ but drop the sensitivity model. \emph{Expected gain, calibrated}: the candidate with the largest expected gain under the point law (the $\G=1$ bound) is deployed iff that gain exceeds a threshold, calibrated by the conformal step of \cref{thm:conformal} over a grid of 30 thresholds. \emph{Expected gain, uncalibrated}: deployed iff the expected gain is positive. The runs are on split caches rebuilt on our machine from the same models and menus (on CIFAR-100-C one split per held-out type instead of two), so the numbers of \ours{} differ slightly from the main tables (by at most 0.8 points of harm and 0.1 points of gain on held-out types). Intervals are 95\% bootstrap intervals over splits; ``$>\alpha$'' is the share of splits whose harm rate exceeds $\alpha$; CVaR is the mean gain of the worst 5\% of test domains, pooled over splits.

\begin{table}[h]
\centering\footnotesize
\caption{Score ablation on CIFAR-10-C and CIFAR-100-C ($\alpha=0.1$). Harm (\%), gain (points).}
\label{S-tab:ablation}
\setlength{\tabcolsep}{3pt}
\begin{tabular}{lr>{\columncolor{oursbg}}c>{\columncolor{oursbg}}c>{\columncolor{oursbg}}c>{\columncolor{oursbg}}cccc}
\toprule
& & \multicolumn{4}{c}{\ours{}} & \multicolumn{2}{c}{Expected gain, calibrated} & Uncalibrated\\
\cmidrule(lr){3-6}\cmidrule(lr){7-8}\cmidrule(lr){9-9}
Setting & splits & harm [95\% CI] & $>\alpha$ (\%) & gain [95\% CI] & CVaR & harm / gain & $>\alpha$ (\%) & harm / gain\\
\midrule
\input{tables/supp/score_ablation.tex} 
\bottomrule
\end{tabular}
\end{table}
The calibrated expected-gain rule matches \ours{} exactly in three of the eight settings and is within $-0.4$ to $+0.8$ points elsewhere; on learning-rate streams it is safer (harm 1.9--3.4\% against 6.8--7.4\%, no split above $\alpha$ against 20\%). Without calibration the same score harms 10.7\% of the stream domains at $N=64$. On CIFAR-100-C the three rules almost coincide (harm 0.3--0.7\%, gains within 0.4 points, no split above $\alpha$). Calibration is therefore what makes the rule safe, and the sensitivity model is one admissible score among others. Per split, the harm rate of \ours{} exceeds $\alpha$ in 0--20\% of splits, as expected for a guarantee that holds on average over calibration draws; on held-out types, which the guarantee does not cover, the 95\% intervals reach 12.0\% on the learning-rate menu.

\paragraph{Point-wise baselines.} Two simpler point-wise rules were registered before they were run and evaluated with the same menu and the same conformal step as \ours{} (\cref{S-tab:pointwise}), on the splits of earlier runs: for CIFAR-100-C and ImageNet-C the first of the two splits per held-out corruption type of \cref{tab:main} (15 splits; on CIFAR-100-C these are the splits of \cref{S-tab:ablation}), for ImageNet-R the 30 held-out splits of \cref{tab:beyond}. The oracle agrees with the earlier runs on every test domain, so the splits are identical. \emph{Confidence-difference gate} (CDG): use $f_a$ on the flips whose max-softmax confidence rises by more than $\tau$, choose the update with the largest kept confidence gain, and calibrate $\tau$ over 30 values in $[-0.2,0.9]$. \emph{Gain regression} (GBR): a gradient-boosted regressor with the features and hyperparameters of the \ours{} point law predicts $h$ of every flip; each update keeps the flips with positive prediction, the update with the largest predicted gain is chosen, and the deployment threshold is calibrated. GBR matches \ours{} to within 0.2 points (0.02--0.18 below it), so the gain comes from the learned law and the gate rather than from the sensitivity bound, as the expected-gain rule above already suggested. Confidence differences are not a usable gate: calibrated CDG abstains on most CIFAR-100-C and ImageNet-R domains, and uncalibrated it harms 26--52\% of them.

\begin{table}[h]
\centering\footnotesize
\caption{\textbf{Point-wise baselines}, held-out groups, $\alpha=0.1$: harm (\%) / gain (points); in brackets, \ours{} minus the rule with a 95\% bootstrap interval over splits. Number of splits in the header; CIFAR-100-C and ImageNet-C use one split per held-out type, so the \ours{} row differs slightly from \cref{tab:main}, which uses two. CDG: confidence-difference gate; GBR: gain regression on the features of the \ours{} point law.}
\label{S-tab:pointwise}
\setlength{\tabcolsep}{3pt}
\begin{tabular}{lccc}
\toprule
Rule & CIFAR-100-C (15) & ImageNet-C (15) & ImageNet-R (30)\\
\midrule
\ours{} & 0.7 / \textbf{12.75} & 0.0 / \textbf{16.86} & 5.0 / \textbf{4.53}\\
GBR, calibrated & 0.0 / 12.57 & 0.3 / 16.81 & 5.8 / 4.52\\
& \scriptsize(+0.18 [0.01, 0.38]) & \scriptsize(+0.05 [0.03, 0.08]) & \scriptsize(+0.02 [$-$0.09, 0.12])\\
GBR, uncalibrated & 0.0 / 12.57 & 0.3 / 16.81 & 5.8 / 4.52\\
CDG, calibrated & 4.3 / 0.00 & 0.7 / 15.37 & 5.2 / 0.06\\
& \scriptsize(+12.75 [9.68, 15.79]) & \scriptsize(+1.49 [1.39, 1.60]) & \scriptsize(+4.48 [3.63, 5.33])\\
CDG, uncalibrated & \bad{52.0} / $-$1.37 & 0.0 / 14.08 & \bad{26.2} / 2.19\\
\midrule
\textcolor{gray}{Best single update (oracle)} & \textcolor{gray}{-- / 9.75} & \textcolor{gray}{-- / 15.70} & \textcolor{gray}{-- / 3.96}\\
\bottomrule
\end{tabular}
\end{table}

\paragraph{LTT.} LTT and conformal calibration agree when the harm rate is far below $\alpha$; on CIFAR-10-C at $N=64$, LTT lowers the harm rate of \ours{} from 5.0\% to 1.1\% at a cost of 1.8 points.

\paragraph{Smaller menus.} Every update of the menu has to run on each batch. \Cref{S-tab:menu} repeats the held-out evaluation on CIFAR-10-C with sub-menus (one split per held-out type, 15 splits; the full menu has 30). Cost is the run time of the menu in forward passes of $f_0$ on one CPU thread, averaged over batch sizes 16 and 128.

\begin{table}[h]
\centering\footnotesize
\caption{Smaller menus on CIFAR-10-C, held-out types ($\alpha=0.1$). Harm (\%) / gain (points).}
\label{S-tab:menu}
\setlength{\tabcolsep}{4pt}
\begin{tabular}{lc>{\columncolor{oursbg}}ccc}
\toprule
Menu & cost & \ours{} & always adapt (best on cal.) & best single (labels)\\
\midrule
\input{tables/supp/small_menu.tex} 
\bottomrule
\end{tabular}
\end{table}
With three cheap updates (BN, LAME, T3A; about four forward passes) \ours{} keeps 91\% of the gain of the full menu at a harm rate of 4.0\%, and with BN and Tent alone 90\%; every sub-menu still beats the best single update chosen with labels by 2--3 points.

\paragraph{Sensitivity on ImageNet-C ($N=160$, fixed rule).} Gate threshold $t=-0.3,-0.2,-0.1,0,0.1$: 16.36, 16.58, 16.80, 16.96, 16.42 points; discount $\kappa=0,0.25,0.5,0.75,1$: 16.80, 16.80, 16.80, 16.79, 15.64; shrinkage $M=2,5,10$: 16.81, 16.81, 16.80. Harm rates are at most 0.8\% except $\kappa=1$ (1.4\%).

\section{Covering a class-prior shift in calibration}\label{S-app:skew}
On CIFAR-10-C with the four-update menu (BN, Tent, Tent-hi, PL; ResNet-20) the reference and calibration domains contain every uniform domain and the skewed domains of one half of the corruption types (A: Gaussian noise, impulse noise, glass blur, zoom blur, frost, brightness, elastic, JPEG; B: the other seven); test domains are the skewed domains of the other half (5 splits per direction, 220--230 labelled and 70--80 test domains).

\begin{center}\small
\begin{tabular}{lccc}
\toprule
Rule & uniform $\to$ skewed & skew covered, A$\to$B & skew covered, B$\to$A\\
\midrule
Nested rule (fixed) & 73.1 / $-$3.75 & 2.9 / 7.81 & 10.2 / 7.70\\
Nested rule, LTT & 73.1 / $-$3.75 & 1.4 / 7.45 & 8.0 / 7.43\\
\ours{} (self-tuned) & 73.1 / $-$3.74 & 2.3 / 7.82 & 9.2 / 7.73\\
Nested rule, calibrated per batch size $\times$ estimated prior & 73.1 / $-$3.75 & 2.9 / 7.77 & 9.8 / 7.69\\
Best label-free baseline (learned selector) & 74.9 / $-$11.40 & 2.6 / 3.32 & 16.8 / 1.79\\
Oracle single update & -- / 4.34 & -- / 3.80 & -- / 4.81\\
\bottomrule
\end{tabular}
\end{center}
Covering the shift restores the guarantee up to the borderline B$\to$A direction (10.2\% for the fixed rule, 9.2\% for \ours{}); the LTT variant and calibration within groups defined by an estimated class prior keep it below 10\%.

\paragraph{Ten-method menus.} The same design on the 10-method menus of CIFAR-10-C (ResNet-20) and CIFAR-100-C (ResNet-26), 5 splits per direction; the uniform $\to$ skewed column repeats \cref{S-tab:shift}. The ImageNet-C version needs more memory than our local machine has and was not run.

\begin{center}\small
\setlength{\tabcolsep}{4pt}
\begin{tabular}{llccc}
\toprule
& Rule & uniform $\to$ skewed & skew covered, A$\to$B & skew covered, B$\to$A\\
\midrule
CIFAR-10-C & CAG-blend & 68.8 / $-$3.30 & 2.9 / 4.66 & 18.0 / 3.32\\
& Nested rule (fixed) & 68.5 / $-$0.76 & 0.6 / 9.42 & 9.8 / 7.07\\
& \ours{} (self-tuned) & 69.1 / $-$2.06 & 0.3 / 10.06 & 9.8 / 7.36\\
& \ours{}, safe mode & 0.5 / 0.08 & 0.0 / 7.41 & 7.8 / 4.30\\
& Learned selector (conformal) & 76.1 / $-$11.68 & 5.1 / 4.42 & 18.3 / 1.36\\
& Oracle single update & -- / 6.81 & -- / 7.39 & -- / 6.29\\
\midrule
CIFAR-100-C & CAG-blend & 16.3 / 6.55 & 4.9 / 7.45 & 5.3 / 8.32\\
& Nested rule (fixed) & 18.7 / 8.96 & 0.3 / 12.23 & 0.2 / 12.09\\
& \ours{} (self-tuned) & 23.5 / 8.93 & 0.0 / 13.04 & 0.0 / 12.83\\
& \ours{}, safe mode & 4.3 / 2.34 & 0.0 / 12.49 & 0.0 / 10.28\\
& Learned selector (conformal) & 27.5 / 4.54 & 6.6 / 6.65 & 8.5 / 7.05\\
& Oracle single update & -- / 9.35 & -- / 8.98 & -- / 9.67\\
\bottomrule
\end{tabular}
\end{center}
Covering the shift restores the guarantee on both menus; the B$\to$A direction on CIFAR-10-C stays close to $\alpha$ (9.8\%), where CAG-blend and the best baseline exceed it (18\%).
\end{document}

%% file: preamble.tex
\usepackage[letterpaper,textwidth=6.75in,textheight=9.0in,columnsep=0.25in,top=0.85in]{geometry}
\usepackage[T1]{fontenc}
\usepackage{amsmath,amsthm,mathtools}
\usepackage{newtxtext,newtxmath}
\usepackage{microtype}
\usepackage{booktabs,multirow,graphicx,xcolor,enumitem}
\usepackage[small,labelfont=bf,labelsep=colon]{caption}
\usepackage{tikz}
\usetikzlibrary{positioning,arrows.meta,fit,backgrounds,calc}
\usepackage{natbib}
\setcitestyle{square,aysep={,},yysep={;},notesep={, }}
\usepackage[colorlinks=true,citecolor={blue!55!black},linkcolor={blue!55!black},urlcolor={blue!55!black}]{hyperref}
\usepackage[capitalise,nameinlink]{cleveref}
\usepackage{titlesec}
\graphicspath{{figs/}}
\titleformat{\section}{\fontsize{12}{14}\selectfont\bfseries}{\thesection}{0.6em}{}
\titleformat{\subsection}{\fontsize{11}{13}\selectfont\bfseries}{\thesubsection}{0.6em}{}
\titlespacing*{\section}{0pt}{1.3ex plus .4ex minus .2ex}{0.7ex plus .2ex}
\titlespacing*{\subsection}{0pt}{1.0ex plus .3ex minus .2ex}{0.5ex plus .2ex}
\titlespacing*{\paragraph}{0pt}{0.6ex plus .3ex minus .2ex}{0.6em}
\setlist{leftmargin=1.1em,itemsep=0pt,topsep=2pt}

\newtheorem{theorem}{Theorem}
\newtheorem{proposition}[theorem]{Proposition}
\newtheorem{lemma}[theorem]{Lemma}
\newtheorem{corollary}[theorem]{Corollary}
\newtheorem{assumption}{Assumption}
\newcommand{\G}{\Gamma}
\newcommand{\E}{\mathbb{E}}
\newcommand{\R}{\mathcal R}
\newcommand{\C}{\mathcal C}
\newcommand{\A}{\mathcal A}
\newcommand{\LCB}{\mathrm{LCB}}
\newcommand{\ours}{CAG-Nest}

\definecolor{cblue}{HTML}{2F6FB5}
\definecolor{corange}{HTML}{D9825B}
\definecolor{caqua}{HTML}{00B894}
\definecolor{cgray}{HTML}{666666}
\usepackage{colortbl}
\definecolor{oursbg}{HTML}{FFFFFF}
\newcommand{\oursrow}{}
\newcommand{\bad}[1]{\textcolor{corange}{\textbf{#1}}}
\newcommand{\refc}[1]{\textcolor{cgray}{#1}}

%% file: tables/std_heldout_main.tex
Always adapt (best on calibration) & 53.3 / $-$1.96 & 59.7 / $-$1.42 & 38.2 / 5.92 & 37.3 / 5.78 & 1.7 / 15.52 & 1.7 / 15.52 \\
Best label-free baseline, conformal & 6.5 / 6.32$^{\text{LS}}$ & 3.5 / 5.63$^{\text{RM}}$ & 4.2 / 7.87$^{\text{LS}}$ & 1.2 / 7.67$^{\text{COT}}$ & 2.3 / 15.33$^{\text{LS}}$ & 2.8 / 15.00$^{\text{LS}}$ \\
Best label-free baseline, LTT & 5.3 / 6.18$^{\text{LS}}$ & 7.3 / 5.53$^{\text{RM}}$ & 7.7 / 7.82$^{\text{LS}}$ & 8.2 / 7.99$^{\text{COT}}$ & 2.3 / 15.34$^{\text{LS}}$ & 2.8 / 15.03$^{\text{LS}}$ \\
\midrule
CAG-Nest, LTT & 4.5 / 9.94 & 6.2 / \textbf{9.50} & 4.2 / 12.06 & 2.0 / 11.74 & 0.2 / 16.73 & 0.0 / 16.83 \\
\oursrow CAG-Nest (ours) & 3.5 / \textbf{10.65} & 6.7 / 9.49 & 0.3 / \textbf{12.77} & 0.3 / \textbf{11.87} & 0.0 / \textbf{16.86} & 0.0 / \textbf{16.94} \\
\midrule
\refc{Best single update (oracle)} & \refc{-- / 8.86} & \refc{-- / 6.96} & \refc{-- / 9.75} & \refc{-- / 8.76} & \refc{-- / 15.70} & \refc{-- / 15.68} \\
\refc{Oracle gate on one update} & \refc{-- / 15.27} & \refc{-- / 14.44} & \refc{-- / 17.98} & \refc{-- / 17.18} & \refc{-- / 20.10} & \refc{-- / 20.11} \\

%% file: tables/wild_n160_main.tex
Always adapt (best on calibration) & 54.4 / 1.77 & 77.4 / $-$16.55 & 57.1 / 2.37 & 83.1 / $-$12.52 & 57.5 / 0.67 & 66.9 / $-$7.16 \\
Best label-free baseline, conformal & 8.0 / 2.75$^{\text{LS}}$ & 5.6 / 1.08$^{\text{LS}}$ & 6.1 / 3.00$^{\text{NN}}$ & 5.1 / 0.42$^{\text{LS}}$ & 3.2 / 2.16$^{\text{LS}}$ & 3.2 / 1.63$^{\text{LS}}$ \\
Best label-free baseline, LTT & 5.4 / 2.40$^{\text{LS}}$ & 5.0 / 1.04$^{\text{LS}}$ & 7.0 / 3.01$^{\text{NN}}$ & 5.3 / 0.38$^{\text{LS}}$ & 3.6 / 2.13$^{\text{LS}}$ & 3.9 / 1.55$^{\text{LS}}$ \\
\midrule
CAG-Nest, LTT & 2.0 / 3.24 & 5.5 / 3.94 & 2.0 / 2.63 & 2.8 / 2.20 & 2.5 / 0.51 & 2.7 / 3.05 \\
\oursrow CAG-Nest (ours) & 3.0 / \textbf{6.80} & 8.8 / \textbf{4.10} & 1.7 / \textbf{5.28} & 5.6 / \textbf{2.37} & 0.4 / \textbf{4.02} & 3.8 / \textbf{3.46} \\
\midrule
\refc{Best single update (oracle)} & \refc{-- / 4.90} & \refc{-- / 1.93} & \refc{-- / 3.62} & \refc{-- / 0.75} & \refc{-- / 2.70} & \refc{-- / 1.95} \\
\refc{Oracle gate on one update} & \refc{-- / 12.83} & \refc{-- / 11.14} & \refc{-- / 10.23} & \refc{-- / 7.53} & \refc{-- / 7.68} & \refc{-- / 7.39} \\

%% file: refs.tex
\providecommand{\natexlab}[1]{#1}

%% file: tables/supp/std_heldout.tex
Always adapt (best on calibration) & 53.3 / $-$1.96 & 59.7 / $-$1.42 & 38.2 / 5.92 & 37.3 / 5.78 & 1.7 / 15.52 & 1.7 / 15.52 \\
Best label-free baseline, conformal & 6.5 / 6.32$^{\text{LS}}$ & 3.5 / 5.63$^{\text{RM}}$ & 4.2 / 7.87$^{\text{LS}}$ & 1.2 / 7.67$^{\text{COT}}$ & 2.3 / 15.33$^{\text{LS}}$ & 2.8 / 15.00$^{\text{LS}}$ \\
Best label-free baseline, LTT & 5.3 / 6.18$^{\text{LS}}$ & 7.3 / 5.53$^{\text{RM}}$ & 7.7 / 7.82$^{\text{LS}}$ & 8.2 / 7.99$^{\text{COT}}$ & 2.3 / 15.34$^{\text{LS}}$ & 2.8 / 15.03$^{\text{LS}}$ \\
\midrule
CAG (strata) & 5.5 / 4.70 & 7.5 / 3.23 & 4.8 / 5.61 & 6.3 / 4.59 & 1.7 / 15.50 & 1.7 / 15.52 \\
CAG-blend & 6.8 / 7.13 & 5.3 / 6.10 & 4.3 / 8.47 & 3.8 / 8.17 & 9.7 / 13.29 & 10.5 / 12.29 \\
CAG-Nest, fixed $t,\kappa$ & 4.5 / 9.94 & 6.2 / \textbf{9.52} & 4.2 / 12.06 & 2.0 / 11.74 & 0.2 / 16.73 & 0.0 / 16.83 \\
CAG-Nest, LTT & 4.5 / 9.94 & 6.2 / 9.50 & 4.2 / 12.06 & 2.0 / 11.74 & 0.2 / 16.73 & 0.0 / 16.83 \\
\oursrow CAG-Nest (ours) & 3.5 / \textbf{10.65} & 6.7 / 9.49 & 0.3 / \textbf{12.77} & 0.3 / \textbf{11.87} & 0.0 / \textbf{16.86} & 0.0 / \textbf{16.94} \\
\midrule
\refc{Best single update (oracle)} & \refc{-- / 8.86} & \refc{-- / 6.96} & \refc{-- / 9.75} & \refc{-- / 8.76} & \refc{-- / 15.70} & \refc{-- / 15.68} \\
\refc{Oracle gate on one update} & \refc{-- / 15.27} & \refc{-- / 14.44} & \refc{-- / 17.98} & \refc{-- / 17.18} & \refc{-- / 20.10} & \refc{-- / 20.11} \\

%% file: tables/supp/wild_n160.tex
Always adapt (best on calibration) & 54.4 / 1.77 & 77.4 / $-$16.55 & 57.1 / 2.37 & 83.1 / $-$12.52 & 57.5 / 0.67 & 66.9 / $-$7.16 \\
Best label-free baseline, conformal & 8.0 / 2.75$^{\text{LS}}$ & 5.6 / 1.08$^{\text{LS}}$ & 6.1 / 3.00$^{\text{NN}}$ & 5.1 / 0.42$^{\text{LS}}$ & 3.2 / 2.16$^{\text{LS}}$ & 3.2 / 1.63$^{\text{LS}}$ \\
Best label-free baseline, LTT & 5.4 / 2.40$^{\text{LS}}$ & 5.0 / 1.04$^{\text{LS}}$ & 7.0 / 3.01$^{\text{NN}}$ & 5.3 / 0.38$^{\text{LS}}$ & 3.6 / 2.13$^{\text{LS}}$ & 3.9 / 1.55$^{\text{LS}}$ \\
\midrule
CAG (strata) & 5.8 / 1.33 & 2.6 / 0.32 & 8.5 / 2.32 & 1.9 / 0.18 & 7.3 / 1.04 & 3.2 / $-$0.19 \\
CAG-blend & 2.6 / 2.47 & 6.1 / 1.24 & 2.6 / 2.59 & 5.5 / 0.34 & 3.4 / 0.57 & 3.1 / 1.82 \\
CAG-Nest, fixed $t,\kappa$ & 7.5 / 4.40 & 8.3 / 4.08 & 4.1 / 2.68 & 6.1 / \textbf{2.39} & 4.2 / 0.72 & 5.6 / 3.24 \\
CAG-Nest, LTT & 2.0 / 3.24 & 5.5 / 3.94 & 2.0 / 2.63 & 2.8 / 2.20 & 2.5 / 0.51 & 2.7 / 3.05 \\
\oursrow CAG-Nest (ours) & 3.0 / \textbf{6.80} & 8.8 / \textbf{4.10} & 1.7 / \textbf{5.28} & 5.6 / 2.37 & 0.4 / \textbf{4.02} & 3.8 / \textbf{3.46} \\
\midrule
\refc{Best single update (oracle)} & \refc{-- / 4.90} & \refc{-- / 1.93} & \refc{-- / 3.62} & \refc{-- / 0.75} & \refc{-- / 2.70} & \refc{-- / 1.95} \\
\refc{Oracle gate on one update} & \refc{-- / 12.83} & \refc{-- / 11.14} & \refc{-- / 10.23} & \refc{-- / 7.53} & \refc{-- / 7.68} & \refc{-- / 7.39} \\

%% file: tables/supp/std_n160.tex
Always adapt (best on calibration) & 48.6 / $-$0.21 & 60.6 / $-$1.53 & 37.9 / 6.09 & 37.6 / 5.74 & 1.8 / 15.59 & 1.8 / 15.59 \\
Best label-free baseline, conformal & 6.3 / 5.50$^{\text{LS}}$ & 3.4 / 5.49$^{\text{RM}}$ & 3.6 / 7.25$^{\text{LS}}$ & 1.2 / 7.51$^{\text{COT}}$ & 1.8 / 15.37$^{\text{COT}}$ & 2.0 / 14.71$^{\text{COT}}$ \\
Best label-free baseline, LTT & 5.4 / 5.22$^{\text{LS}}$ & 5.8 / 5.38$^{\text{LS}}$ & 3.1 / 7.20$^{\text{LS}}$ & 6.9 / 7.97$^{\text{COT}}$ & 5.2 / 15.40$^{\text{NN}}$ & 2.8 / 14.88$^{\text{LS}}$ \\
\midrule
CAG (strata) & 6.2 / 4.57 & 6.9 / 3.41 & 5.3 / 5.41 & 6.6 / 4.94 & 1.8 / 15.58 & 1.8 / 15.58 \\
CAG-blend & 6.4 / 6.93 & 4.1 / 5.99 & 4.1 / 8.34 & 2.6 / 8.19 & 7.7 / 13.68 & 8.1 / 13.19 \\
CAG-Nest, fixed $t,\kappa$ & 3.7 / 10.06 & 6.1 / \textbf{9.54} & 3.9 / 12.01 & 2.4 / 11.59 & 0.1 / 16.80 & 0.0 / 16.81 \\
CAG-Nest, LTT & 3.6 / 10.06 & 4.4 / 9.37 & 3.5 / 12.00 & 2.4 / 11.59 & 0.1 / 16.80 & 0.0 / 16.81 \\
\oursrow CAG-Nest (ours) & 3.2 / \textbf{10.58} & 6.0 / 9.52 & 0.3 / \textbf{12.70} & 0.8 / \textbf{11.73} & 0.0 / \textbf{16.96} & 0.0 / \textbf{16.97} \\
\midrule
\refc{Best single update (oracle)} & \refc{-- / 8.71} & \refc{-- / 6.81} & \refc{-- / 9.68} & \refc{-- / 8.72} & \refc{-- / 15.75} & \refc{-- / 15.74} \\
\refc{Oracle gate on one update} & \refc{-- / 15.27} & \refc{-- / 14.44} & \refc{-- / 17.98} & \refc{-- / 17.18} & \refc{-- / 20.10} & \refc{-- / 20.11} \\

%% file: tables/supp/std_n64.tex
Always adapt (best on calibration) & 50.8 / $-$0.12 & 59.9 / $-$1.38 & 37.6 / 5.88 & 37.6 / 5.71 & 1.7 / 15.46 & 1.6 / 15.49 \\
Best label-free baseline, conformal & 4.6 / 3.95$^{\text{LS}}$ & 3.5 / 5.33$^{\text{RM}}$ & 2.8 / 6.74$^{\text{COT}}$ & 1.2 / 7.33$^{\text{COT}}$ & 1.2 / 15.25$^{\text{COT}}$ & 1.7 / 14.56$^{\text{COT}}$ \\
Best label-free baseline, LTT & 4.5 / 2.28$^{\text{AETTA}}$ & 4.3 / 5.14$^{\text{RM}}$ & 3.7 / 6.78$^{\text{COT}}$ & 2.9 / 7.63$^{\text{COT}}$ & 1.9 / 15.27$^{\text{COT}}$ & 1.9 / 14.39$^{\text{COT}}$ \\
\midrule
CAG (strata) & 6.7 / 3.81 & 7.4 / 2.90 & 3.5 / 4.65 & 3.9 / 4.40 & 1.6 / 15.41 & 1.6 / 15.33 \\
CAG-blend & 5.3 / 5.70 & 5.5 / 5.67 & 4.0 / 7.14 & 2.6 / 7.40 & 6.4 / 14.23 & 7.4 / 13.76 \\
CAG-Nest, fixed $t,\kappa$ & 5.0 / 8.99 & 4.9 / \textbf{8.67} & 4.2 / 11.54 & 4.1 / 11.08 & 0.4 / 16.38 & 0.5 / 16.41 \\
CAG-Nest, LTT & 1.1 / 7.19 & 1.8 / 7.69 & 1.4 / 10.88 & 1.0 / 10.45 & 0.4 / 16.38 & 0.5 / 16.41 \\
\oursrow CAG-Nest (ours) & 4.3 / \textbf{9.49} & 5.4 / 8.40 & 1.3 / \textbf{12.01} & 2.6 / \textbf{11.11} & 0.0 / \textbf{16.61} & 0.1 / \textbf{16.64} \\
\midrule
\refc{Best single update (oracle)} & \refc{-- / 8.86} & \refc{-- / 6.97} & \refc{-- / 9.70} & \refc{-- / 8.72} & \refc{-- / 15.65} & \refc{-- / 15.64} \\
\refc{Oracle gate on one update} & \refc{-- / 15.27} & \refc{-- / 14.44} & \refc{-- / 17.98} & \refc{-- / 17.18} & \refc{-- / 20.10} & \refc{-- / 20.11} \\

%% file: tables/supp/world_ref_std.tex
\refc{Best whole update (oracle)} & \refc{-- / 8.86} & \refc{-- / 6.96} & \refc{-- / 9.75} & \refc{-- / 8.76} & \refc{-- / 15.70} & \refc{-- / 15.68} \\
\refc{Oracle gate on one update} & \refc{-- / 15.27} & \refc{-- / 14.44} & \refc{-- / 17.98} & \refc{-- / 17.18} & \refc{-- / 20.10} & \refc{-- / 20.11} \\
\refc{Any model correct (oracle)} & \refc{-- / 22.46} & \refc{-- / 19.85} & \refc{-- / 29.09} & \refc{-- / 25.81} & \refc{-- / 25.76} & \refc{-- / 26.50} \\
\midrule
Majority vote of $f_0$ and the menu & 53.0 / 2.09 & 58.0 / $-$0.89 & 27.0 / 8.21 & 35.3 / 6.67 & 2.0 / 12.57 & 3.0 / 11.96 \\
Most confident model per point & 53.0 / $-$0.04 & 56.3 / 1.01 & 35.7 / 2.39 & 43.3 / 1.71 & 0.0 / 12.64 & 1.3 / 14.27 \\
\midrule
A/B test, 30 labels & 0.0 / 3.33 & 0.1 / 3.06 & 0.1 / 2.80 & 0.1 / 2.79 & 0.0 / 6.02 & 0.0 / 6.71 \\
A/B test, 100 labels & 0.1 / 6.29 & 0.0 / 5.49 & 0.1 / 6.86 & 0.1 / 6.38 & 0.0 / 12.99 & 0.0 / 13.00 \\
A/B test, 300 labels & 0.0 / 7.75 & 0.0 / 6.41 & 0.0 / 8.63 & 0.0 / 7.94 & 0.0 / 14.91 & 0.0 / 14.88 \\
A/B point estimate, 300 labels & 4.2 / 8.60 & 2.7 / 6.78 & 7.1 / 9.37 & 4.2 / 8.47 & 1.2 / 15.41 & 0.7 / 15.38 \\

%% file: tables/supp/world_ref_wild.tex
\refc{Best whole update (oracle)} & \refc{-- / 4.95} & \refc{-- / 2.04} & \refc{-- / 3.62} & \refc{-- / 0.79} & \refc{-- / 2.71} & \refc{-- / 1.95} \\
\refc{Oracle gate on one update} & \refc{-- / 12.83} & \refc{-- / 11.14} & \refc{-- / 10.23} & \refc{-- / 7.53} & \refc{-- / 7.68} & \refc{-- / 7.39} \\
\refc{Any model correct (oracle)} & \refc{-- / 24.84} & \refc{-- / 22.83} & \refc{-- / 18.77} & \refc{-- / 15.16} & \refc{-- / 11.29} & \refc{-- / 10.32} \\
\midrule
Majority vote of $f_0$ and the menu & 59.0 / $-$5.27 & 74.3 / $-$13.75 & 61.7 / $-$2.40 & 75.7 / $-$10.58 & 67.0 / $-$6.99 & 68.0 / $-$7.72 \\
Most confident model per point & 97.3 / $-$21.04 & 94.0 / $-$20.45 & 99.3 / $-$18.57 & 99.7 / $-$20.78 & 40.7 / 1.20 & 35.0 / 1.45 \\
\midrule
A/B test, 30 labels & 0.1 / 0.31 & 0.1 / 0.27 & 0.1 / 0.20 & 0.0 / 0.04 & 0.0 / 0.06 & 0.0 / 0.06 \\
A/B test, 100 labels & 0.1 / 2.40 & 0.1 / 0.97 & 0.1 / 1.87 & 0.1 / 0.15 & 0.0 / 0.49 & 0.0 / 0.47 \\
A/B test, 300 labels & 0.0 / 4.00 & 0.0 / 1.54 & 0.0 / 2.99 & 0.0 / 0.42 & 0.0 / 1.53 & 0.0 / 1.21 \\
A/B point estimate, 300 labels & 8.3 / 4.71 & 3.3 / 1.89 & 13.1 / 3.41 & 4.1 / 0.66 & 4.6 / 2.53 & 2.4 / 1.79 \\

%% file: tables/supp/shift.tex
CIFAR-10-C, 10 upd. & batch 16$\to$128 & 4.7 / 5.75$^{\text{LS}}$ & 8.3 / 7.66 & 2.7 / 10.52 & 0.0 / 0.00 & 9.45 \\
 & batch 128$\to$16 & 10.7 / 4.96$^{\text{LS}}$ & 3.5 / 6.03 & 11.2 / 9.82 & 0.0 / 0.00 & 8.27 \\
 & severity low$\to$high & 8.0 / 7.20$^{\text{LS}}$ & 4.0 / 10.70 & 1.7 / 16.14 & 1.5 / 8.96 & 14.68 \\
 & prior uniform$\to$skewed & 76.1 / $-$11.68$^{\text{LS}}$ & 68.8 / $-$3.30 & 69.1 / $-$2.06 & 0.5 / 0.08 & 6.81 \\
\midrule
CIFAR-10-C, LR & batch 16$\to$128 & 0.1 / 6.14$^{\text{RM}}$ & 7.5 / 6.67 & 7.9 / 9.39 & 0.0 / 0.00 & 7.66 \\
 & batch 128$\to$16 & 31.6 / $-$2.91$^{\text{RM}}$ & 1.6 / 2.26 & 73.7 / $-$5.19 & 0.0 / 0.00 & 6.26 \\
 & severity low$\to$high & 5.8 / 10.34$^{\text{RM}}$ & 3.7 / 10.42 & 2.5 / 14.82 & 2.5 / 9.13 & 12.60 \\
 & prior uniform$\to$skewed & 4.9 / 3.10$^{\text{RM}}$ & 54.0 / $-$5.66 & 70.8 / $-$4.65 & 0.7 / 0.01 & 4.23 \\
\midrule
CIFAR-100-C, 10 upd. & batch 16$\to$128 & 9.7 / 8.32$^{\text{LS}}$ & 14.1 / 8.77 & 0.0 / 13.11 & 0.0 / 0.00 & 11.12 \\
 & batch 128$\to$16 & 34.1 / $-$4.70$^{\text{LS}}$ & 11.7 / 6.33 & 8.1 / 10.85 & 0.0 / 0.00 & 8.38 \\
 & severity low$\to$high & 7.5 / 10.21$^{\text{LS}}$ & 2.8 / 12.24 & 0.0 / 16.18 & 0.0 / 9.39 & 13.68 \\
 & prior uniform$\to$skewed & 27.5 / 4.54$^{\text{LS}}$ & 16.3 / 6.55 & 23.5 / 8.93 & 4.3 / 2.34 & 9.35 \\
\midrule
CIFAR-100-C, LR & batch 16$\to$128 & 17.1 / 9.31$^{\text{COT}}$ & 6.5 / 9.13 & 0.3 / 12.11 & 0.0 / 0.00 & 10.29 \\
 & batch 128$\to$16 & 0.7 / 6.26$^{\text{COT}}$ & 0.1 / 4.15 & 74.3 / $-$3.44 & 0.0 / 0.00 & 7.23 \\
 & severity low$\to$high & 5.0 / 12.28$^{\text{COT}}$ & 3.3 / 12.25 & 0.0 / 15.27 & 0.0 / 9.32 & 12.88 \\
 & prior uniform$\to$skewed & 12.1 / 7.24$^{\text{COT}}$ & 17.7 / 6.89 & 28.0 / 7.60 & 5.6 / 3.29 & 8.26 \\
\midrule
ImageNet-C, 10 upd. & batch 16$\to$128 & 0.0 / 16.41$^{\text{LS}}$ & 1.1 / 16.06 & 0.0 / 18.00 & 0.0 / 0.00 & 17.13 \\
 & batch 128$\to$16 & 5.9 / 13.68$^{\text{LS}}$ & 15.3 / 10.84 & 0.1 / 15.71 & 0.0 / 0.00 & 14.27 \\
 & severity low$\to$high & 0.3 / 21.40$^{\text{LS}}$ & 6.8 / 19.63 & 0.0 / 22.37 & 0.0 / 5.79 & 21.81 \\
 & prior uniform$\to$skewed & 3.7 / 14.81$^{\text{LS}}$ & 5.7 / 14.83 & 0.7 / 15.46 & 0.0 / 1.64 & 15.83 \\
\midrule
ImageNet-C, LR & batch 16$\to$128 & 0.0 / 16.30$^{\text{LS}}$ & 3.3 / 16.43 & 0.0 / 17.98 & 0.0 / 0.00 & 17.14 \\
 & batch 128$\to$16 & 10.3 / 11.77$^{\text{LS}}$ & 20.9 / 7.69 & 0.0 / 15.78 & 0.0 / 0.00 & 14.23 \\
 & severity low$\to$high & 4.0 / 19.02$^{\text{LS}}$ & 0.2 / 21.47 & 0.2 / 22.37 & 0.0 / 5.67 & 21.77 \\
 & prior uniform$\to$skewed & 4.1 / 14.37$^{\text{LS}}$ & 7.6 / 13.78 & 1.5 / 15.44 & 0.0 / 0.00 & 15.82 \\

%% file: tables/supp/beyond_all.tex
ImageNet-R, ResNet-50 & held out (30) & 32.5 / 2.07 & LS (c) 6.9 / 2.42 & 1.5 / 1.44 & 5.0 / 4.53 & 100 & 4.6 / 4.51 & 3.96\\
 & $N=20$ (20) & 32.8 / 2.00 & COT (c) 7.4 / 1.31 & 2.6 / 0.71 & 4.0 / 1.01 & 23 & 3.4 / 0.80 & 3.95\\
 & $N=64$ (20) & 32.8 / 2.00 & LS (c) 5.1 / 1.57 & 3.5 / 1.33 & 5.2 / 3.77 & 72 & 5.1 / 3.74 & 3.97\\
 & $N=160$ (20) & 32.4 / 1.99 & LS (c) 7.6 / 2.14 & 5.2 / 1.90 & 1.8 / 5.78 & 100 & 1.6 / 5.79 & 3.85\\
\addlinespace[2pt]
ImageNet-V2, ResNet-50 & held out (6) & 94.8 / $-$0.14 & Dis2 (L) 5.2 / 0.02 & 5.7 / 0.00 & 3.6 / 0.14 & 19 & 3.6 / 0.14 & 0.65\\
 & $N=20$ (20) & 86.1 / $-$0.09 & ATC (c) 6.0 / 0.00 & 3.5 / 0.01 & 5.1 / 0.02 & 12 & 5.0 / 0.02 & 0.63\\
 & $N=64$ (20) & 88.9 / $-$0.08 & ATC (c) 6.6 / 0.00 & 4.4 / 0.05 & 2.8 / 0.23 & 21 & 2.8 / 0.23 & 0.67\\
\addlinespace[2pt]
DomainNet-126, ResNet-50 & held out (12) & 51.7 / 0.06 & LS (c) 3.6 / 0.20 & 6.9 / 0.13 & 5.7 / 1.76 & 100 & 4.7 / 1.21 & 0.88\\
 & $N=20$ (20) & 52.2 / 0.06 & LS (c) 0.0 / 0.00 & 2.3 / 0.05 & 4.1 / 0.07 & 14 & 3.7 / 0.06 & 0.87\\
 & $N=64$ (20) & 50.2 / 0.10 & LS (c) 3.8 / 0.13 & 3.2 / 0.11 & 1.4 / 1.90 & 77 & 1.4 / 1.89 & 0.91\\
\addlinespace[2pt]
ImageNet-R, CLIP & held out (30) & 40.4 / 0.57 & LS (c) 9.8 / 0.28 & 7.7 / 0.02 & 22.1 / 0.94 & 100 & 18.1 / 1.40 & 2.07\\
 & $N=20$ (20) & 46.1 / 0.22 & LS (c) 0.0 / 0.00 & 7.9 / 0.04 & 5.0 / 0.05 & 12 & 4.8 / 0.05 & 2.08\\
 & $N=64$ (20) & 41.8 / 0.39 & LS (c) 5.5 / 0.22 & 6.5 / 0.02 & 4.3 / 0.42 & 23 & 4.3 / 0.42 & 2.06\\
 & $N=160$ (20) & 40.1 / 0.58 & LS (c) 8.8 / 0.35 & 6.0 / 0.04 & 5.5 / 2.79 & 97 & 5.5 / 2.75 & 2.05\\
\addlinespace[2pt]
ImageNet-V2, CLIP & held out (6) & 61.5 / 0.10 & AETTA (c) 9.4 / 0.00 & 6.8 / 0.00 & 3.6 / 0.19 & 20 & 3.6 / 0.19 & 0.88\\
 & $N=20$ (20) & 67.2 / 0.06 & LS (c) 0.0 / 0.00 & 2.6 / 0.00 & 2.9 / 0.00 & 5 & 2.9 / 0.00 & 0.90\\
 & $N=64$ (20) & 61.1 / 0.07 & AETTA (c) 8.0 / 0.00 & 4.8 / 0.00 & 5.3 / 0.22 & 23 & 5.3 / 0.21 & 0.93\\
\addlinespace[2pt]
DomainNet-126, CLIP & held out (12) & 50.9 / 0.27 & LS (c) 6.9 / 0.47 & 5.0 / 0.03 & 16.0 / 0.75 & 78 & 15.6 / 0.74 & 1.06\\
 & $N=20$ (20) & 50.5 / 0.25 & ATC (c) 6.0 / 0.33 & 3.3 / 0.01 & 5.2 / 0.06 & 13 & 5.1 / 0.05 & 1.06\\
 & $N=64$ (20) & 48.8 / 0.28 & Conf. (c) 7.5 / 0.42 & 4.8 / 0.01 & 4.6 / 0.43 & 34 & 4.5 / 0.43 & 1.08\\
\addlinespace[2pt]
ImageNet-C, ViT-B/16 & held out (30) & 2.7 / 5.76 & LS (L) 2.2 / 6.01 & 10.0 / 3.59 & 0.0 / 6.97 & 100 & 0.0 / 5.16 & 6.39\\
 & $N=20$ (20) & 5.6 / 4.69 & Dis2 (c) 2.8 / 2.93 & 6.4 / 3.98 & 1.7 / 5.28 & 84 & 1.2 / 4.75 & 6.40\\
 & $N=64$ (20) & 2.7 / 5.70 & LS (c) 1.1 / 4.55 & 6.4 / 4.55 & 0.1 / 6.67 & 100 & 0.0 / 5.44 & 6.38\\
 & $N=160$ (20) & 2.4 / 5.75 & LS (L) 1.8 / 5.92 & 5.4 / 4.89 & 0.0 / 6.98 & 100 & 0.0 / 5.74 & 6.40\\
 & $N=240$ (20) & 2.8 / 5.59 & LS (L) 2.0 / 5.95 & 8.2 / 4.17 & 0.0 / 7.00 & 100 & 0.0 / 5.43 & 6.30\\
\addlinespace[2pt]
CIFAR-10-C, batch size 1 & held out (30) & 51.7 / $-$0.25 & LS (c) 5.7 / 1.10 & 5.2 / 1.59 & 7.2 / 5.60 & 100 & 6.8 / 4.80 & 3.24\\
 & $N=20$ (20) & 49.0 / 0.11 & Dis2 (c) 6.8 / 0.56 & 3.0 / 0.42 & 4.4 / 0.48 & 30 & 3.1 / 0.35 & 3.24\\
 & $N=64$ (20) & 48.4 / 0.12 & LS (c) 3.2 / 0.68 & 4.8 / 0.90 & 4.5 / 1.93 & 57 & 4.3 / 1.66 & 3.20\\
 & $N=160$ (20) & 46.0 / 0.12 & LS (c) 6.1 / 1.25 & 7.1 / 1.72 & 6.2 / 5.28 & 96 & 5.8 / 5.03 & 3.19\\
\addlinespace[2pt]
CIFAR-10-C, continual & held out (30) & 17.4 / 15.05 & LS (L) 8.8 / 15.40 & 4.7 / 15.43 & 1.5 / 18.61 & 100 & 1.4 / 14.72 & 17.00\\
 & $N=60$ (20) & 23.9 / 12.47 & COT (L) 5.1 / 15.13 & 4.5 / 15.17 & 2.0 / 18.28 & 100 & 1.3 / 11.95 & 17.03\\
 & $N=150$ (20) & 22.7 / 13.11 & LS (L) 6.0 / 15.16 & 7.4 / 15.36 & 1.5 / 18.59 & 100 & 1.1 / 13.30 & 16.98\\
\addlinespace[2pt]
ImageNet-C $\to$ ImageNet-R & transfer (5) & 35.0 / 1.54 & -- & 37.1 / 1.38 & 29.5 / 2.07 & 100 & 0.0 / 0.00 & 3.96\\
\addlinespace[2pt]
ImageNet-C $\to$ ImageNet-V2 & transfer (5) & 76.0 / $-$1.24 & -- & 72.1 / $-$1.05 & 69.2 / $-$0.66 & 100 & 0.0 / 0.00 & 0.65\\

%% file: tables/supp/score_ablation_main.tex
C10 Held out, 10 meth. & 3.7 / 10.64 & 3.7 / 10.64 & 3.7 / 10.64 \\
C10 Held out, 9 LR & 7.5 / 9.44 & 6.5 / 9.27 & 1.8 / 8.87 \\
C10 $N=64$, 10 meth. & 3.1 / 9.70 & 3.5 / 9.89 & 4.7 / 9.94 \\
C10 $N=160$, 10 meth. & 3.9 / 10.48 & 3.9 / 10.48 & 3.9 / 10.48 \\
C10 Streams 64, 10 meth. & 3.3 / 4.20 & 3.3 / 4.99 & 10.7 / 5.35 \\
C10 Streams 160, 10 meth. & 3.2 / 6.78 & 3.2 / 6.78 & 3.2 / 6.78 \\
C10 Streams 64, 9 LR & 6.8 / 3.19 & 3.4 / 3.04 & 0.5 / 1.45 \\
C10 Streams 160, 9 LR & 7.4 / 4.03 & 1.9 / 3.67 & 0.5 / 2.38 \\
\midrule
C100 Held out, 10 meth. & 0.7 / 12.75 & 0.7 / 12.75 & 0.7 / 12.75 \\
C100 Held out, 9 LR & 0.3 / 11.86 & 0.3 / 11.80 & 0.3 / 11.44 \\

%% file: tables/supp/score_ablation.tex
Held out, 10 methods & 30 & 3.7 [1.7, 6.0] & 7 & 10.64 [8.3, 13.1] & $-$0.9 & 3.7 / 10.64 & 7 & 3.7 / 10.64 \\
Held out, 9 learning rates & 30 & 7.5 [3.8, 12.0] & 10 & 9.44 [7.2, 11.9] & $-$1.3 & 6.5 / 9.27 & 10 & 1.8 / 8.87 \\
$N=64$, 10 methods & 6 & 3.1 [1.8, 4.6] & 0 & 9.70 [9.3, 10.0] & $-$1.2 & 3.5 / 9.89 & 0 & 4.7 / 9.94 \\
$N=160$, 10 methods & 6 & 3.9 [2.7, 5.4] & 0 & 10.48 [9.9, 11.0] & $-$1.4 & 3.9 / 10.48 & 0 & 3.9 / 10.48 \\
Streams $N=64$, 10 methods & 6 & 3.3 [1.7, 4.9] & 0 & 4.20 [2.8, 5.6] & $-$0.9 & 3.3 / 4.99 & 0 & 10.7 / 5.35 \\
Streams $N=160$, 10 methods & 6 & 3.2 [1.7, 4.9] & 0 & 6.78 [6.6, 7.0] & $-$0.5 & 3.2 / 6.78 & 0 & 3.2 / 6.78 \\
Streams $N=64$, 9 learning rates & 10 & 6.8 [4.3, 9.4] & 20 & 3.19 [2.9, 3.5] & $-$2.8 & 3.4 / 3.04 & 0 & 0.5 / 1.45 \\
Streams $N=160$, 9 learning rates & 10 & 7.4 [4.8, 10.2] & 20 & 4.03 [3.8, 4.3] & $-$1.9 & 1.9 / 3.67 & 0 & 0.5 / 2.38 \\
\midrule
CIFAR-100-C, Held out, 10 methods & 15 & 0.7 [0.0, 1.7] & 0 & 12.75 [9.7, 15.8] & 1.1 & 0.7 / 12.75 & 0 & 0.7 / 12.75 \\
CIFAR-100-C, Held out, 9 learning rates & 15 & 0.3 [0.0, 1.0] & 0 & 11.86 [8.9, 14.8] & 0.5 & 0.3 / 11.80 & 0 & 0.3 / 11.44 \\

%% file: tables/supp/small_menu.tex
all ten & 62 & 3.7 / 10.64 & 53.5 / $-$1.97 & 8.86 \\
BN, Tent, EATA, T3A & 16 & 5.3 / 9.46 & 41.0 / 0.22 & 6.79 \\
BN, Tent & 9 & 6.3 / 9.57 & 59.3 / $-$1.42 & 6.61 \\
BN, LAME, T3A & 4 & 4.0 / 9.64 & 46.3 / $-$0.12 & 7.45 \\

%% file: cag_nest.bbl
\begin{thebibliography}{99}\footnotesize
\setlength{\itemsep}{0pt}

\bibitem[Angelopoulos et~al.(2021)]{angelopoulos2021learn}
A.~N. Angelopoulos, S.~Bates, E.~J. Cand\`es, M.~I. Jordan, and L.~Lei.
\newblock Learn then test: Calibrating predictive algorithms to achieve risk control.
\newblock arXiv:2110.01052, 2021.

\bibitem[Angelopoulos et~al.(2024)]{angelopoulos2024conformal}
A.~N. Angelopoulos, S.~Bates, A.~Fisch, L.~Lei, and T.~Schuster.
\newblock Conformal risk control.
\newblock In \emph{ICLR}, 2024.

\bibitem[Ariq et~al.(2026)]{ariq2026certifying}
A.~H. Ariq, H.~Ahmad, A.~Parekh, and A.~M. Chowdhury.
\newblock Certifying whether to adapt: Baseline-relative {PAC-Bayes}--{MMD} guarantees for test-time adaptation.
\newblock arXiv:2605.21783, 2026.

\bibitem[Balachandran(2026)]{balachandran2026pay}
V.~B. Balachandran.
\newblock Pay only for disagreement: Certified no-regression verdicts for model updates with matching label-complexity bounds.
\newblock arXiv:2609.17560, 2026.

\bibitem[Bansal et~al.(2019)]{bansal2019updates}
G.~Bansal, B.~Nushi, E.~Kamar, D.~S. Weld, W.~S. Lasecki, and E.~Horvitz.
\newblock Updates in human-{AI} teams: Understanding and addressing the performance/compatibility tradeoff.
\newblock In \emph{AAAI}, 2019.

\bibitem[Ben-David et~al.(2010)]{bendavid2010theory}
S.~Ben-David, J.~Blitzer, K.~Crammer, A.~Kulesza, F.~Pereira, and J.~W. Vaughan.
\newblock A theory of learning from different domains.
\newblock \emph{Machine Learning}, 79:151--175, 2010.

\bibitem[Boudiaf et~al.(2022)]{boudiaf2022parameter}
M.~Boudiaf, R.~Mueller, I.~Ben~Ayed, and L.~Bertinetto.
\newblock Parameter-free online test-time adaptation.
\newblock In \emph{CVPR}, 2022.

\bibitem[Cauchois et~al.(2024)]{cauchois2024robust}
M.~Cauchois, S.~Gupta, A.~Ali, and J.~C. Duchi.
\newblock Robust validation: Confident predictions even when distributions shift.
\newblock \emph{Journal of the American Statistical Association}, 2024.

\bibitem[Charnes and Cooper(1962)]{charnes1962programming}
A.~Charnes and W.~W. Cooper.
\newblock Programming with linear fractional functionals.
\newblock \emph{Naval Research Logistics Quarterly}, 9:181--186, 1962.

\bibitem[Clopper and Pearson(1934)]{clopper1934use}
C.~J. Clopper and E.~S. Pearson.
\newblock The use of confidence or fiducial limits illustrated in the case of the binomial.
\newblock \emph{Biometrika}, 26(4):404--413, 1934.

\bibitem[Cygert et~al.(2024)]{cygert2024realistic}
S.~Cygert, D.~S{\'o}jka, T.~Trzci{\'n}ski, and B.~Twardowski.
\newblock Realistic evaluation of test-time adaptation algorithms: Unsupervised hyperparameter selection.
\newblock arXiv:2407.14231, 2024.

\bibitem[Deng et~al.(2023)]{deng2023confidence}
W.~Deng, Y.~Suh, S.~Gould, and L.~Zheng.
\newblock Confidence and dispersity speak: Characterizing prediction matrix for unsupervised accuracy estimation.
\newblock In \emph{ICML}, 2023.

\bibitem[Ding et~al.(2021)]{ding2021retiring}
F.~Ding, M.~Hardt, J.~Miller, and L.~Schmidt.
\newblock Retiring {A}dult: New datasets for fair machine learning.
\newblock In \emph{NeurIPS}, 2021.

\bibitem[D{\"o}bler et~al.(2023)]{dobler2023robust}
M.~D{\"o}bler, R.~A. Marsden, and B.~Yang.
\newblock Robust mean teacher for continual and gradual test-time adaptation.
\newblock In \emph{CVPR}, 2023.

\bibitem[Dorn and Guo(2023)]{dorn2023sharp}
J.~Dorn and K.~Guo.
\newblock Sharp sensitivity analysis for inverse propensity weighting via quantile balancing.
\newblock \emph{Journal of the American Statistical Association}, 2023.

\bibitem[Dosovitskiy et~al.(2021)]{dosovitskiy2021image}
A.~Dosovitskiy, L.~Beyer, A.~Kolesnikov, D.~Weissenborn, X.~Zhai, T.~Unterthiner, M.~Dehghani, M.~Minderer, G.~Heigold, S.~Gelly, J.~Uszkoreit, and N.~Houlsby.
\newblock An image is worth 16x16 words: Transformers for image recognition at scale.
\newblock In \emph{ICLR}, 2021.

\bibitem[Elmecker-Plakolm et~al.(2025)]{elmecker2026provably}
L.~Elmecker-Plakolm, P.~Fasterling, P.~Sosnin, C.~Tsay, and M.~Wicker.
\newblock Provably safe model updates.
\newblock arXiv:2512.01899, 2025.

\bibitem[Fern{\'a}ndez-Barrios et~al.(2026)]{fernandez2026disagreement}
R.~Fern{\'a}ndez-Barrios, I.~Pastor-L{\'o}pez, A.~Gonz{\'a}lez-Santocildes, and P.~Garc{\'i}a~Bringas.
\newblock When disagreement labels do not identify {F1} rankings.
\newblock arXiv:2611.01712, 2026.

\bibitem[Garg et~al.(2022)]{garg2022leveraging}
S.~Garg, S.~Balakrishnan, Z.~C. Lipton, B.~Neyshabur, and H.~Sedghi.
\newblock Leveraging unlabeled data to predict out-of-distribution performance.
\newblock In \emph{ICLR}, 2022.

\bibitem[Geifman and El-Yaniv(2017)]{geifman2017selective}
Y.~Geifman and R.~El-Yaniv.
\newblock Selective classification for deep neural networks.
\newblock In \emph{NeurIPS}, 2017.

\bibitem[Han et~al.(2026)]{han2026premise}
W.~Han, L.~Qu, Z.~Li, and L.~Liang.
\newblock The premise is the problem: Exchangeability failure in self-monitored test-time adaptation.
\newblock arXiv:2610.07038, 2026.

\bibitem[He et~al.(2016)]{he2016deep}
K.~He, X.~Zhang, S.~Ren, and J.~Sun.
\newblock Deep residual learning for image recognition.
\newblock In \emph{CVPR}, 2016.

\bibitem[Hendrycks et~al.(2021)]{hendrycks2021many}
D.~Hendrycks, S.~Basart, N.~Mu, S.~Kadavath, F.~Wang, E.~Dorundo, R.~Desai, T.~Zhu, S.~Parajuli, M.~Guo, D.~Song, J.~Steinhardt, and J.~Gilmer.
\newblock The many faces of robustness: A critical analysis of out-of-distribution generalization.
\newblock In \emph{ICCV}, 2021.

\bibitem[Hendrycks and Dietterich(2019)]{hendrycks2019benchmarking}
D.~Hendrycks and T.~Dietterich.
\newblock Benchmarking neural network robustness to common corruptions and perturbations.
\newblock In \emph{ICLR}, 2019.

\bibitem[Hoeffding(1963)]{hoeffding1963probability}
W.~Hoeffding.
\newblock Probability inequalities for sums of bounded random variables.
\newblock \emph{Journal of the American Statistical Association}, 58(301):13--30, 1963.

\bibitem[Iwasawa and Matsuo(2021)]{iwasawa2021test}
Y.~Iwasawa and Y.~Matsuo.
\newblock Test-time classifier adjustment module for model-agnostic domain generalization.
\newblock In \emph{NeurIPS}, 2021.

\bibitem[Jhawar and Wang(2026)]{jhawar2026identifiable}
K.~Jhawar and L.~Wang.
\newblock When is test-time adaptation identifiable from unlabeled evidence?
\newblock arXiv:2609.11235, 2026.

\bibitem[Lai et~al.(2023)]{lai2023improving}
Y.-A. Lai, E.~Mansimov, Y.~Xie, and Y.~Zhang.
\newblock Improving prediction backward-compatibility in {NLP} model upgrade with gated fusion.
\newblock In \emph{EACL}, 2023.

\bibitem[Laroche et~al.(2019)]{laroche2019safe}
R.~Laroche, P.~Trichelair, and R.~Tachet des Combes.
\newblock Safe policy improvement with baseline bootstrapping.
\newblock In \emph{ICML}, 2019.

\bibitem[Lee(2013)]{lee2013pseudo}
D.-H. Lee.
\newblock Pseudo-label: The simple and efficient semi-supervised learning method for deep neural networks.
\newblock In \emph{ICML Workshop on Challenges in Representation Learning}, 2013.

\bibitem[Lee et~al.(2024{\natexlab{a}})]{lee2024aetta}
T.~Lee, S.~Chottananurak, T.~Gong, and S.-J. Lee.
\newblock {AETTA}: Label-free accuracy estimation for test-time adaptation.
\newblock In \emph{CVPR}, 2024.

\bibitem[Lee et~al.(2024{\natexlab{b}})]{lee2024entropy}
J.~Lee, D.~Jung, S.~Lee, J.~Park, J.~Shin, U.~Hwang, and S.~Yoon.
\newblock Entropy is not enough for test-time adaptation: From the perspective of disentangled factors.
\newblock In \emph{ICLR}, 2024.

\bibitem[Lu et~al.(2023)]{lu2023characterizing}
Y.~Lu, Y.~Qin, R.~Zhai, A.~Shen, K.~Chen, Z.~Wang, S.~Kolouri, S.~Stepputtis, J.~Campbell, and K.~Sycara.
\newblock Characterizing out-of-distribution error via optimal transport.
\newblock In \emph{NeurIPS}, 2023.

\bibitem[Madras et~al.(2018)]{madras2018predict}
D.~Madras, T.~Pitassi, and R.~Zemel.
\newblock Predict responsibly: Improving fairness and accuracy by learning to defer.
\newblock In \emph{NeurIPS}, 2018.

\bibitem[Marsden et~al.(2024)]{marsden2024universal}
R.~A. Marsden, M.~D{\"o}bler, and B.~Yang.
\newblock Universal test-time adaptation through weight ensembling, diversity weighting, and prior correction.
\newblock In \emph{WACV}, 2024.

\bibitem[McNemar(1947)]{mcnemar1947note}
Q.~McNemar.
\newblock Note on the sampling error of the difference between correlated proportions or percentages.
\newblock \emph{Psychometrika}, 12(2):153--157, 1947.

\bibitem[Mozannar and Sontag(2020)]{mozannar2020consistent}
H.~Mozannar and D.~Sontag.
\newblock Consistent estimators for learning to defer to an expert.
\newblock In \emph{ICML}, 2020.

\bibitem[Niu et~al.(2022)]{niu2022efficient}
S.~Niu, J.~Wu, Y.~Zhang, Y.~Chen, S.~Zheng, P.~Zhao, and M.~Tan.
\newblock Efficient test-time model adaptation without forgetting.
\newblock In \emph{ICML}, 2022.

\bibitem[Niu et~al.(2023)]{niu2023towards}
S.~Niu, J.~Wu, Y.~Zhang, Z.~Wen, Y.~Chen, P.~Zhao, and M.~Tan.
\newblock Towards stable test-time adaptation in dynamic wild world.
\newblock In \emph{ICLR}, 2023.

\bibitem[Peng et~al.(2019)]{peng2019moment}
X.~Peng, Q.~Bai, X.~Xia, Z.~Huang, K.~Saenko, and B.~Wang.
\newblock Moment matching for multi-source domain adaptation.
\newblock In \emph{ICCV}, 2019.

\bibitem[Podkopaev and Ramdas(2021)]{podkopaev2021distribution}
A.~Podkopaev and A.~Ramdas.
\newblock Distribution-free uncertainty quantification for classification under label shift.
\newblock In \emph{UAI}, 2021.

\bibitem[Press et~al.(2023)]{press2023rdumb}
O.~Press, S.~Schneider, M.~K{\"u}mmerer, and M.~Bethge.
\newblock {RDumb}: A simple approach that questions our progress in continual test-time adaptation.
\newblock In \emph{NeurIPS}, 2023.

\bibitem[Radford et~al.(2021)]{radford2021learning}
A.~Radford, J.~W. Kim, C.~Hallacy, A.~Ramesh, G.~Goh, S.~Agarwal, G.~Sastry, A.~Askell, P.~Mishkin, J.~Clark, G.~Krueger, and I.~Sutskever.
\newblock Learning transferable visual models from natural language supervision.
\newblock In \emph{ICML}, 2021.

\bibitem[Recht et~al.(2019)]{recht2019imagenet}
B.~Recht, R.~Roelofs, L.~Schmidt, and V.~Shankar.
\newblock Do {ImageNet} classifiers generalize to {ImageNet}?
\newblock In \emph{ICML}, 2019.

\bibitem[Rehan et~al.(2026)]{rehan2026forge}
M.~Rehan, H.~Ali, M.~A. Munir, and M.~Amjad.
\newblock {FORGE}: Forward-only test-time adaptation for integer-only vision models on microcontrollers.
\newblock \emph{TMLR}, 2026.

\bibitem[Rosenbaum(2002)]{rosenbaum2002observational}
P.~R. Rosenbaum.
\newblock \emph{Observational Studies}.
\newblock Springer, 2nd edition, 2002.

\bibitem[Rosenfeld and Garg(2023)]{rosenfeld2023almost}
E.~Rosenfeld and S.~Garg.
\newblock (Almost) provable error bounds under distribution shift via disagreement discrepancy.
\newblock In \emph{NeurIPS}, 2023.

\bibitem[Saerens et~al.(2002)]{saerens2002adjusting}
M.~Saerens, P.~Latinne, and C.~Decaestecker.
\newblock Adjusting the outputs of a classifier to new a priori probabilities: A simple procedure.
\newblock \emph{Neural Computation}, 14(1):21--41, 2002.

\bibitem[Saito et~al.(2019)]{saito2019semi}
K.~Saito, D.~Kim, S.~Sclaroff, T.~Darrell, and K.~Saenko.
\newblock Semi-supervised domain adaptation via minimax entropy.
\newblock In \emph{ICCV}, 2019.

\bibitem[Schirmer et~al.(2025)]{schirmer2025monitoring}
M.~Schirmer, M.~Jazbec, C.~A. Naesseth, and E.~Nalisnick.
\newblock Monitoring risks in test-time adaptation.
\newblock In \emph{NeurIPS}, 2025.

\bibitem[Schneider et~al.(2020)]{schneider2020improving}
S.~Schneider, E.~Rusak, L.~Eck, O.~Bringmann, W.~Brendel, and M.~Bethge.
\newblock Improving robustness against common corruptions by covariate shift adaptation.
\newblock In \emph{NeurIPS}, 2020.

\bibitem[Sheng and Lu(2026)]{sheng2026universal}
J.~Sheng and Y.~Lu.
\newblock No universal signal predicts sample-level {LLM} regression under version updates.
\newblock arXiv:2608.13607, 2026.

\bibitem[Singh et~al.(2026)]{singh2026reliability}
V.~Singh, D.~Ganguly, W.~Chen, S.~Sahoo, S.~Sankar, B.~Zhang, M.~Hariri, S.~Wang, O.~Zafar, C.~Gagn{\'e}, and V.~Chaudhary.
\newblock Reliability-gated source anchoring for continual test-time adaptation.
\newblock arXiv:2605.14063, 2026.

\bibitem[Tan(2006)]{tan2006distributional}
Z.~Tan.
\newblock A distributional approach for causal inference using propensity scores.
\newblock \emph{Journal of the American Statistical Association}, 101(476):1619--1637, 2006.

\bibitem[Tr{\"a}uble et~al.(2021)]{trauble2021backward}
F.~Tr{\"a}uble, J.~von K{\"u}gelgen, M.~Kleindessner, F.~Locatello, B.~Sch{\"o}lkopf, and P.~Gehler.
\newblock Backward-compatible prediction updates: A probabilistic approach.
\newblock In \emph{NeurIPS}, 2021.

\bibitem[Usama and Qadir(2026)]{usama2026where}
M.~Usama and M.~S. Qadir.
\newblock Where did the update go? {C}ertifying declared change envelopes for model updates.
\newblock arXiv:2611.04192, 2026.

\bibitem[Vovk et~al.(2005)]{vovk2005algorithmic}
V.~Vovk, A.~Gammerman, and G.~Shafer.
\newblock \emph{Algorithmic Learning in a Random World}.
\newblock Springer, 2005.

\bibitem[Wakayama(2026)]{wakayama2026decision}
T.~Wakayama.
\newblock A decision-theoretic view of test-time training: When, how far, and which directions to adapt.
\newblock In \emph{ICML}, 2026.

\bibitem[Wang et~al.(2021)]{wang2021tent}
D.~Wang, E.~Shelhamer, S.~Liu, B.~Olshausen, and T.~Darrell.
\newblock Tent: Fully test-time adaptation by entropy minimization.
\newblock In \emph{ICLR}, 2021.

\bibitem[Wang et~al.(2022)]{wang2022continual}
Q.~Wang, O.~Fink, L.~Van~Gool, and D.~Dai.
\newblock Continual test-time domain adaptation.
\newblock In \emph{CVPR}, 2022.

\bibitem[Wang et~al.(2026)]{wang2026fragmentation}
L.~Wang, J.~Li, X.~Sun, X.~Hu, Z.~Gu, J.~Liu, S.~Nelakuditi, and Y.~Tong.
\newblock Should this case be adapted? {P}rediction fragmentation controls test-time adaptation.
\newblock arXiv:2609.20700, 2026.

\bibitem[Xie et~al.(2024)]{xie2024mano}
R.~Xie, A.~Odonnat, V.~Feofanov, W.~Deng, J.~Zhang, and B.~An.
\newblock {MaNo}: Exploiting matrix norm for unsupervised accuracy estimation under distribution shifts.
\newblock In \emph{NeurIPS}, 2024.

\bibitem[Yan et~al.(2021)]{yan2021positive}
S.~Yan, Y.~Xiong, K.~Kundu, S.~Yang, S.~Deng, M.~Wang, W.~Xia, and S.~Soatto.
\newblock Positive-congruent training: Towards regression-free model updates.
\newblock In \emph{CVPR}, 2021.

\bibitem[Zhang et~al.(2026)]{zhang2026portal}
J.~Zhang, X.~Wen, L.~Li, and Y.~Chen.
\newblock When should we intervene at test time?
\newblock arXiv:2610.37658, 2026.

\bibitem[Zhao et~al.(2019)]{zhao2019sensitivity}
Q.~Zhao, D.~S. Small, and B.~B. Bhattacharya.
\newblock Sensitivity analysis for inverse probability weighting estimators via the percentile bootstrap.
\newblock \emph{Journal of the Royal Statistical Society: Series B}, 81(4):735--761, 2019.

\bibitem[Zhao et~al.(2023)]{zhao2023pitfalls}
H.~Zhao, Y.~Liu, A.~Alahi, and T.~Lin.
\newblock On pitfalls of test-time adaptation.
\newblock In \emph{ICML}, 2023.

\end{thebibliography}
